\pdfoutput=1
\documentclass{article}

\PassOptionsToPackage{numbers}{natbib}
\usepackage[main, final]{neurips_2026}

\usepackage[utf8]{inputenc}
\usepackage[T1]{fontenc}
\usepackage{url}
\usepackage{booktabs}
\usepackage{amsfonts}
\usepackage{nicefrac}
\usepackage{microtype}
\usepackage{xcolor}

\usepackage{amsmath}
\usepackage{mathtools}
\usepackage{pifont}
\usepackage{multicol}
\usepackage{multirow}
\usepackage{makecell}
\usepackage{colortbl}
\usepackage{float}
\usepackage{enumitem}
\usepackage{algorithm}
\usepackage{algorithmic}
\usepackage{hyperref}

\hypersetup{
    colorlinks = true,
    linkcolor  = red,
    urlcolor   = magenta,
    citecolor  = cvprblue,
    pdftitle   = {ReGen: Agentic Video World Modeling with Synergized Reasoning and Generation},
    pdfauthor  = {Chenguo Lin, Yu Tang, Weiqiao Zheng, Enhua Jiang, Zhiguang Liu, Maomao Li, Muxi Chen, Xiaojia Chen, Shisheng Huang, Jianhuan Zhuo, Zilin Yang, Jiarong Ou, Rui Chen, Yadong Mu},
}
\definecolor{cvprblue}{rgb}{0.21,0.49,0.74}
\definecolor{mygray}{gray}{0.94}
\definecolor{first}{rgb}{0.62,0.79,0.96}
\definecolor{second}{rgb}{0.80,0.90,0.98}
\definecolor{third}{rgb}{0.92,0.96,1.00}
\newcommand{\name}{\textsc{ReGen}}
\newcommand{\tighthl}[2]{
  \begingroup
  \setlength{\fboxsep}{0pt}
  \colorbox{#1}{\strut #2}
  \endgroup
}

\newcolumntype{C}{>{\centering\arraybackslash}p{3.4em}}

\title{ReGen: Agentic Video World Modeling with Synergized Reasoning and Generation}

\author{Chenguo Lin$^{1}$, Yu Tang$^{2}$, Weiqiao Zheng$^{2}$, Enhua Jiang$^{2}$, \\ \textbf{Zhiguang Liu$^{2}$, Maomao Li$^{2}$, Muxi Chen$^{2}$, Xiaojia Chen$^{2}$, Shisheng Huang$^{2}$}, \\ \textbf{Jianhuan Zhuo$^{2}$, Zilin Yang$^{2}$, Jiarong Ou$^{2}$, Rui Chen$^{2}$, Yadong Mu$^{1}$} \\
$^1$Peking University, $^2$Tencent Hy \\
\textbf{\url{https://chenguolin.github.io/projects/regen}}
}

\begin{document}

\maketitle

\begin{abstract}
    Video world models aim to simulate environmental dynamics under interaction.
However, most existing approaches entangle transition reasoning with pixel-level generation within a single model, thereby limiting narrative continuity and long-horizon coherence.
We reformulate video world modeling as an \textbf{agentic process that synergizes reasoning and generation}, and present \textbf{\name{}}, which couples a streaming vision-language planner with a causal diffusion generator.
At each step, the planner infers a \textbf{structured action-state specification} from history, while the generator realizes it as the next video segment.
The planner further verifies the outcome and decides to continue, end, or re-generate, forming a closed-loop sense-plan-act-verify pipeline.
To support this formulation, we carefully construct \textbf{a large-scale action-grounded video dataset with over 2M segments} that instantiates the planner-generator interface, and introduce \textbf{action-grounded reward alignment} that turns the action specification into an enforced reward and mitigates semantic drift across segments.
Experiments show that \name{} improves long-horizon narrative coherence over prior work, supporting autonomous long-horizon rollouts without step-by-step user intervention.

\end{abstract}

\section{Introduction}\label{sec:intro}

Video world models aim to simulate how visual environments evolve over interactions, with applications in embodied intelligence, autonomous driving, and interactive content creation~\citep{ha2018world,genie2,genie3,russell2025gaia,xiang2025pan,ye2026world,gao2026dreamdojo,li2026causal}.
A dominant line of recent progress treats this problem as long video generation~\citep{huang2025self,liu2025rolling,hong2025relic,sun2025worldplay,wang2026matrix}, where a diffusion transformer (DiT)~\citep{peebles2023scalable} rolls out frames autoregressively from an initial observation and user interactions~\citep{yang2025longlive,shin2025motionstream,yesiltepe2025infinity,ji2025memflow}.
However, as horizons grow, this forces a single model to solve two problems at once: \textbf{reasoning what happens next} and \textbf{generating how it appears visually}.

This monolithic paradigm has at least three inherent limitations.
First, causal reasoning about state transitions is compressed into implicit pattern matching over pixels, far exceeding what a diffusion model is trained for~\citep{wan2025wan,wu2025hunyuanvideo,team2025longcat,agarwal2025cosmos,hacohen2026ltx}.
Meanwhile, prior works generally operate under fixed initial conditioning~\citep{huang2025self,liu2025rolling,cui2025self,team2026advancing} or treat changing text prompts as interaction signals~\citep{yang2025longlive,yesiltepe2025infinity,ji2025memflow} rather than autonomous planning, which severely limits narrative dynamics and often leads to first-frame sticking and repetitive actions~\citep{cui2026lol,zhao2026relax,xiang2026pathwise}.
Most critically, the entire generation pipeline is open-loop: without an explicit transition plan to check against, there is no mechanism to detect drift or recover from accumulated errors, leaving the rapidly growing reasoning capabilities of large language models (LLMs) and vision-language models (VLMs)~\citep{guo2025deepseek,yang2025qwen3,seed2025seed1_5vl,team2025kimi,li2025xiaomi} untapped.

\begin{figure}[t]
    \begin{center}
    \includegraphics[width=\textwidth]{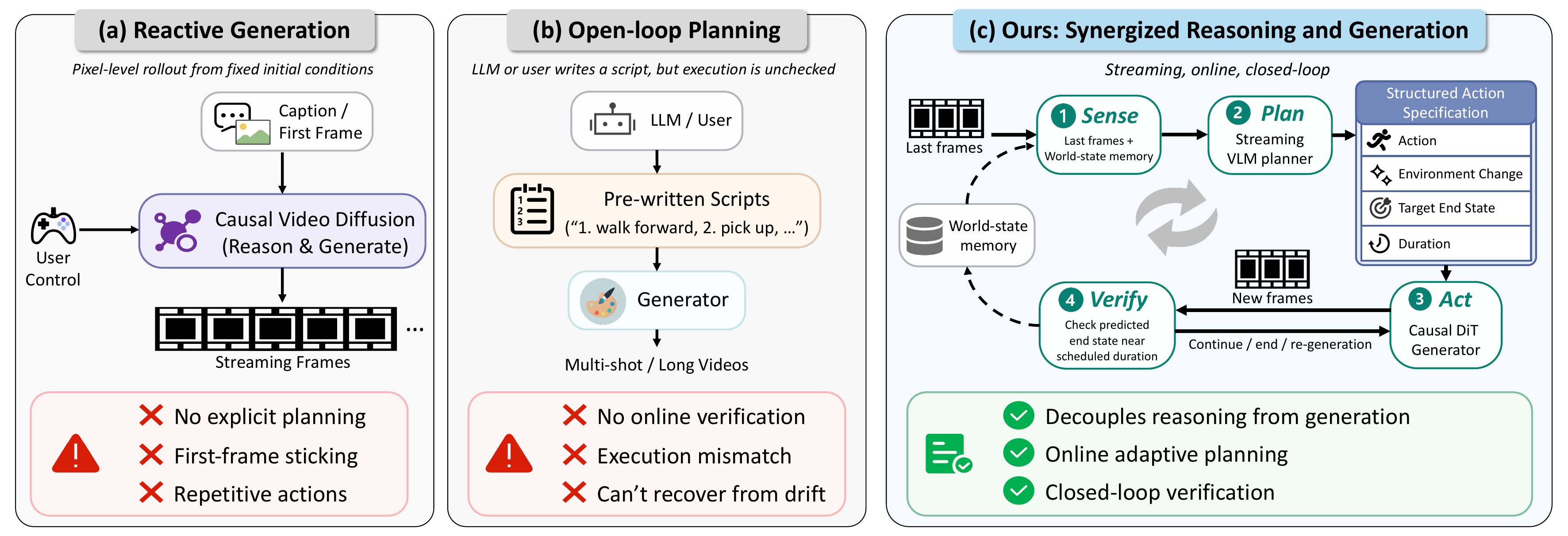}
    \end{center}
    \vspace{-0.2cm}
    \caption{\textbf{Agentic World Modeling}.
    (a) \textbf{Reactive generation}~\citep{yang2025longlive,yesiltepe2025infinity,sun2025worldplay,team2026advancing} rolls out pixels from a fixed initial condition and user interactions without reasoning. (b) \textbf{Open-loop planning}~\citep{cai2025moc,luo2026shotstream,zeng2025coagent,yang2026spiral} commits to a pre-written script without online verification. (c) \textbf{Ours} closes the loop, coupling a streaming VLM planner with a causal DiT via structured action specifications checked at every step.}
    \label{fig:idea}
    \vspace{-0.2cm}
\end{figure}

In this work, we approach video world modeling as an \textbf{agentic process} rather than a pure generation task.
As shown in Figure~\ref{fig:idea}, a capable world model should not merely generate pixels, but also repeatedly (1) sense the current world state, (2) plan the next transition, (3) simulate the corresponding event, and (4) verify whether the result matches the intended transition.

Based on this perspective, we present \textbf{\name{}}, \textbf{an agentic framework that synergizes reasoning and generation} for video world modeling.
It consists of a streaming VLM as the underlying planner and a causal DiT as the generation engine.
The VLM maintains a compact world-state memory as context, and at each step, issues a \textbf{structured action specification}, including (1) the next intended action, (2) the expected environmental change, (3) the target end state, and (4) the predicted duration.
The DiT realizes this specification causally, and its output is fed back to the VLM for inline verification near the predicted duration, deciding to \textit{continue}, \textit{end}, or \textit{re-generate} based on whether the simulated visual content matches the contracted end state, so that the next segment is planned from what was \emph{actually} observed, closing the \textit{sense-plan-act-verify} loop.

To support this formulation, we carefully curate a large-scale \textbf{action-grounded video dataset} with segment-level annotations, including subjects driving world evolution, action sequences, environmental changes, and corresponding end states, that standard video datasets~\citep{nan2024openvid,ju2024miradata,li2025sekai,wang2025spatialvid,wen2025dynamicverse} do not provide.
These annotations instantiate the shared protocol between planner and generator: the VLM is trained to predict them and the DiT to realize them, aligning their interfaces by design.
We further tighten this coupling with an \textbf{action-grounded reward alignment} stage that uses action specifications as a structured reward target, turning the instructions from a soft textual hint into an enforced reward and reducing semantic drift across segments.

Quantitative evaluations show that \name{} improves over strong long-video generation baselines on long-horizon generation fidelity and semantic narrative continuity.
Each essential component of our method is verified through ablation studies.

Our contributions can be summarized as follows:
\begin{itemize}[leftmargin=20pt, topsep=0pt]
    \item We reformulate video world modeling as an \textbf{agentic process} and propose \name{}, a closed-loop framework coupling a streaming VLM planner with a causal DiT generator.
    \item We design a \textbf{structured action specification protocol} as a shared planner-generator interface, and curate an \textbf{action-grounded dataset} with 400K videos and 2M annotated segments.
    \item We introduce \textbf{action-grounded reward alignment}, optimizing generator outputs against planner-consistent verification signals to enforce the contract and reduce semantic drift across segments.
    \item Experiments show that \name{} improves long-horizon fidelity and narrative coherence, supporting coherent autonomous long-horizon rollouts without step-wise guidance.
\end{itemize}

\vspace{-0.1cm}

\section{Related Work}\label{sec:related}

\vspace{-0.1cm}
\subsection{Video World Models}

\vspace{-0.1cm}
Video world models predict visual evolution under specified conditions through video generation.
A dominant line targets long-horizon generation, where causal diffusion~\citep{chen2024diffusion,yin2025causvid,huang2025self,zhu2026causal} and follow-up methods based on more sophisticated context modeling~\citep{liu2025rolling,cui2025self,lu2025reward} and scaling up model size~\citep{hong2025relic,sun2025worldplay} have extended coherent generation to multiple minutes, and efficient streaming architectures~\citep{po2025long,teng2025magi,davinci-magihuman-2026,yuan2026helios} further enable real-time inference.
Some of these methods support interactive prompt switching during generation~\citep{yang2025longlive,yesiltepe2025infinity,li2026rolling}, allowing users to steer narrative direction on the fly.
However, narrative evolution still relies on user-supplied prompts or a static initial condition.

Building on these generation capabilities, interactive world models go a step further by conditioning on low-level actions to simulate environment dynamics.
Early work demonstrates playable game environments at interactive rates~\citep{valevski2024diffusion,alonso2024diffusion,guo2025mineworld}, and subsequent efforts extend the paradigm to open-ended worlds and real-time generation~\citep{genie2,mao2025yume,he2025matrix,wang2026matrix,team2026inspatio}, robotic and embodied simulation~\citep{chen2025large,gao2026dreamdojo,ye2026world,li2026causal}, and large-scale foundation models pretrained on massive video corpora~\citep{ali2025world,hyworld2025,team2026advancing}.
Despite rapid scaling in both lines of work, existing methods largely adopt a monolithic design in which a single model implicitly handles both state reasoning and pixel synthesis, without a dedicated module for causal planning or verification.

\subsection{LLM/VLM-Guided Visual Generation}

\vspace{-0.2cm}
LLMs and VLMs have been increasingly adopted as planners for visual content creation.
Early methods use an LLM to decompose a prompt into multi-scene plans, such as spatial layouts, pose sequences, or shot scripts, and execute generation in a single forward pass~\citep{lin2023videodirectorgpt,song2024directorllm,wang2026dreamrunner,zhuang2024vlogger}.
These pipelines are open-loop, as the planner commits to an entire plan before any frame is produced, with no mechanism to detect or correct deviations during generation.
More recently, multi-agent frameworks have introduced iterative refinement for cinematic storytelling and multi-modal production~\citep{sun2026muse,wang2026mavis,wu2025automated}, knowledge-grounded and skill-augmented generation~\citep{feng2026gen,he2026gems}, and planner-generator loops with self-improvement or verifier-triggered re-generation for video synthesis~\citep{soni2024videoagent,zeng2025coagent,yang2026spiral}, yet in these works the plan is largely written upfront from a goal or prompt, rather than conditioned step by step on the frames the generator actually produces, and the video backbone is treated as a plug-and-play executor without joint architectural or efficiency co-design.
Similarly, multi-shot video generation methods~\citep{LCT,cai2025moc,luo2026shotstream,an2025onestory} address cross-shot visual consistency through shared attention or context tuning, but focus on the generation infrastructure rather than autonomous planning and verification.

In embodied AI, the sense-plan-act loop is well established, from grounding LLM plans in physical affordances~\citep{ahn2022can,liang2023code} to closed-loop replanning from environment feedback and self-verifying agents~\citep{huang2022inner,wang2023voyager,skreta2024replan}.
\name{} brings this paradigm into video world modeling in a step-wise closed-loop form, where a VLM autonomously plans structured action specifications with predicted durations, a causal DiT executes generation, and the same VLM verifies outcomes inline before the next cycle.

\vspace{-0.2cm}

\section{Method}\label{sec:method}

\vspace{-0.1cm}
\subsection{Agentic Framework Overview}\label{subsec:framework}

\begin{figure}[t]
    \begin{center}
    \includegraphics[width=\textwidth]{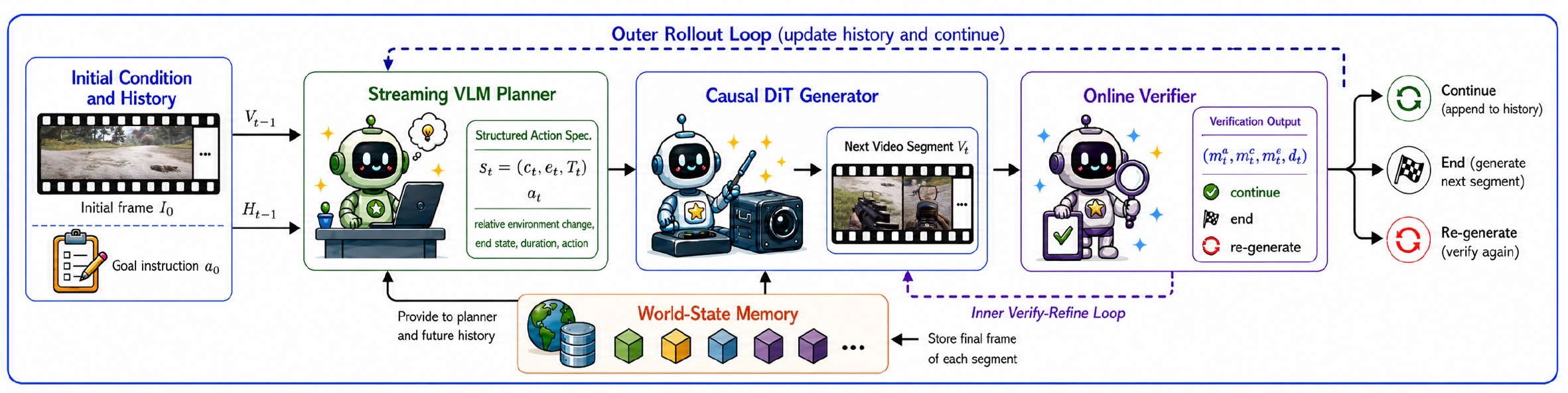}
    \end{center}
    \vspace{-0.4cm}
    \caption{\textbf{Agentic Framework Overview}: a causal DiT generator (Section~\ref{subsec:dit}) couples with a streaming VLM planner (Section~\ref{subsec:vlm}) in a verified loop for long-horizon video world modeling.}
    \label{fig:framework}
    \vspace{-0.2cm}
\end{figure}

\vspace{-0.2cm}
Video world modeling aims to simulate the next visual observation $V_{t}$ given the history $\mathcal{H}_{t-1}$ and action $a_t$.
Most prior studies~\citep{genie2,huang2025self,yang2025longlive,hong2025relic,sun2025worldplay,wang2026matrix,team2026advancing} formulate this problem as causal video generation, in which viewpoint controls or user-specified prompts are treated as ``actions'', and train an autoregressive DiT $p_\psi(V_t|\mathcal{H}_{t-1},a_t)$.
Rather than entangling transition reasoning with visual generation in a single model, we propose \name{}, which \emph{externalizes high-level transition reasoning} into an explicit planner while leaving low-level dynamics to the DiT, via an agentic \textit{sense-plan-act-verify} closed loop.
As shown in Figure~\ref{fig:framework}, \name{} is composed of a causal DiT generator $p_\psi(V_t|\mathcal{H}_{t-1},s_t, a_t)$ (Section~\ref{subsec:dit}) and a streaming VLM planner $\pi_\theta(s_t,a_t|\mathcal{H}_{t-1})$ (Section~\ref{subsec:vlm}):
\begin{equation}
    p_{\theta,\psi}(V_t|\mathcal{H}_{t-1})=
    \mathbb{E}_{(s_t,a_t) \sim \pi_\theta(\cdot|\mathcal{H}_{t-1})}
    \left[p_\psi(V_t|\mathcal{H}_{t-1},s_t, a_t)\right],
\end{equation}
where $s_t$ denotes the next environment state corresponding to the action $a_t$.
As detailed in Section~\ref{sec:dataset}, we introduce a structured action specification protocol, and define:
\begin{equation}
    s_t\coloneqq (c^{\text{delta}}_t,\ e_t,\ T_t),
\end{equation}
where $c^{\text{delta}}_t$ describes the change of the environment relative to the previous state,  $e_t$ denotes the resulting end state, and $T_t$ specifies the action duration in physical time.

Starting from an initial condition $\mathcal{H}_0\coloneqq(I_0,a_0)$, including the first frame $I_0$ and/or a global instruction $a_0$, the framework evolves autoregressively.
At step $t$, the planner $\pi_\theta$ takes the history $\mathcal{H}_{t-1}$ and emits $(s_t, a_t)$, while the generator $p_\psi$ simulates the next observation $V_t$ conditioned on them.
An online verifier $\phi_\theta(\cdot|V_t,s_t,a_t)$, which shares the same weights with the planner $\pi_\theta$, is additionally introduced to evaluate whether $V_t$ satisfies $(s_t,a_t)$, and provides a decision $d_t\in\{\textsc{continue}, \textsc{end}, \textsc{re-generate}\}$ around time $T_t$, enabling adaptive correction and preventing long-horizon drift.
For re-generation, the planner first revises the failing fields of $s_t$ via a \textsc{refine} prompt, providing the generator with a different conditioning signal rather than re-sampling under the same specification.
Every retry restarts from the last accepted history, and rejected candidates are discarded without entering $\mathcal{H}_t$ or the KV cache, so failed attempts cost computation but rarely accumulate drift.
To further align the generator with the planner’s intent, we perform reinforcement post-training as described in Section~\ref{subsec:rl}.
The complete rollout pseudocode is provided in Appendix~\ref{apx:alg}.

\subsection{Causal DiT Generator}\label{subsec:dit}

\subsubsection{Action-grounded Conditioning}

\vspace{-0.1cm}
\paragraph{Segment-wise Cross Attention}
Unlike conventional DiT models~\citep{kong2024hunyuanvideo,wu2025hunyuanvideo,wan2025wan,hacohen2026ltx} that condition all video latents on a single global caption via cross-attention, \name{} treats each video as a sequence of action-defined segments, each associated with a structured caption.
We impose a block-diagonal cross-attention mask so that latents within each segment attend only to their corresponding text embeddings, while temporal dependencies across segments are handled by self-attention.
Each structured caption contains a shared global instruction and control object, together with the segment-specific environmental change $c^{\text{delta}}_t$, action label $a_t$, and resulting end state $e_t$.

\vspace{-0.2cm}
\paragraph{Action Injection}
To further strengthen action grounding, we encode action labels via SigLIP~\citep{tschannen2025siglip}, and inject them via segment-scoped FiLM modulation~\citep{perez2018film}.
Specifically, for segment $j$, we apply
\[
\mathbf{h}_j \leftarrow (1+\boldsymbol{\gamma}_j) \odot \mathrm{LN}(\mathbf{h}_j) + \boldsymbol{\beta}_j,\quad
(\boldsymbol{\gamma}_j, \boldsymbol{\beta}_j) = \mathrm{MLP}(\mathrm{SigLIP}(a_j)),
\]
to the corresponding video latents $\mathbf{h}_j$ after each self-attention block.
These two text conditioning mechanisms serve complementary roles: templated structured captions preserve and leverage pretrained text-conditioning capabilities, while explicit action injection provides disentangled control signals, similar to viewpoint or low-level action conditioning in previous works~\citep{hong2025relic,sun2025worldplay,team2026advancing}.

\vspace{-0.2cm}
\paragraph{End State as Memory}
The generator $p_\psi$ is a causal DiT, where previously generated clean frames are used as context for denoising the current ones.
This design enables long-horizon extrapolation via sliding-window attention and attention sink~\citep{xiao2024efficient,yang2025longlive,liu2025rolling}, while KV caching significantly accelerates inference.
However, sliding window limits accessible history and introduces forgetting.
Prior work addresses this based on viewpoint coverage~\citep{yu2025context,li2025vmem,chen2025deepverse} or sophisticated retrieval mechanisms~\citep{ji2025memflow,cai2025moc}.
In contrast, our action-grounded formulation provides a simpler and more effective solution by retaining the final frame of each segment as memory $\mathcal{H}_{t-1}$.
Since each segment terminates at a well-defined post-action world state, these frames serve as compact and semantically aligned summaries of past transitions, offering an efficient trade-off between memory and fidelity.
More details about action-grounded conditioning are provided in Appendix~\ref{apx:dit}.

\subsubsection{Distilled Causal Generation}

Building on the above conditioning design, we distill a multi-step diffusion model into a few-step causal generator via self-forcing~\citep{huang2025self}.
Unlike prior approaches~\citep{yin2025causvid,huang2025self,he2025matrix,hong2025relic}, we omit the ODE-based distillation stage.
Instead, after action-driven supervised fine-tuning, a bidirectional DiT is trained with teacher forcing to learn causal attention, and is then directly reused as the self-forcing student, while the bidirectional one serves as the teacher and fake score model.
This simplification eliminates the need for constructing ODE pairs while maintaining strong performance.
Moreover, because segment-wise conditioning is already applied during teacher training and is designed to be a relative transition, the student can smoothly generate across prompts without KV cache refreshing~\citep{yang2025longlive,yesiltepe2025infinity}.
Training details for the causal DiT generator are provided in Appendix~\ref{apx:dit}.

\vspace{-0.2cm}
\subsection{Streaming VLM Planner}\label{subsec:vlm}

\paragraph{Plan and Verify as a Unified Token Policy}
While the DiT generator supports action-conditioned streaming, requiring step-wise structured prompts is impractical.
We instead target autonomous rollout: given an initial condition, the model plans, generates, and verifies online without human intervention.
To this end, \name{} uses a streaming VLM that unifies planning and verification under a single token policy $p_\theta(Y|\tau, X)$ with prompting type $\tau \in \{\textsc{pred}, \textsc{judge}\}$:
\begin{equation}
    \begin{aligned}
    \textsc{pred}:&\ X = (V_{t-1},\ \mathcal{H}_{t-1}),\ Y = (s_t, a_t) = (c^{\text{delta}}_t,\ e_t,\ T_t,\ a_t), \\
    \textsc{judge}:&\ X = (V_t,\ \mathcal{H}_{t-1},\ s_t,\ a_t),\ Y = (m^a_t,\ m^c_t,\ m^e_t,\ d_t),
    \end{aligned}
    \label{eq:vlm_schemas}
\end{equation}
where $m^c_t, m^e_t, m^a_t \in \{0,1\}$ are per-field agreement flags, and $d_t$ is the verification decision, including \textsc{continue}, \textsc{end}, and \textsc{re-generate}.
When $d_t = \textsc{re-generate}$, the per-field flags indicate which specification fields failed, and the planner revises only those fields via a zero-shot \textsc{refine} prompt before the generator re-generates with the modified condition.
We also provide a compact textual summary of the history in $\mathcal{H}$ to enhance VLM memory, as detailed in Appendix~\ref{apx:vlm}.
This formulation casts the planner and verifier as two prompted views of a shared distribution: $\pi_\theta \equiv p_\theta(\cdot|\textsc{pred},\cdot)$ and $\phi_\theta \equiv p_\theta(\cdot|\textsc{judge},\cdot)$, sharing a common schema and representation space.
A frozen copy $p_{\bar{\theta}}(\cdot|\textsc{judge},\cdot)$ can further serve as a reward model to train both $\pi_\theta$ and $p_\psi$.

\vspace{-0.2cm}
\paragraph{Format Prior SFT and Cross-Task GRPO}
We first distill the structured output format from the action-grounded annotations in Section~\ref{sec:dataset} via a small mixed-task supervised fine-tuning (SFT) over $(\textsc{pred}, \textsc{judge})$.
As cross-entropy quickly saturates, this stage serves as a \emph{format prior}.
Semantic quality is then optimized with GRPO~\citep{shao2024deepseekmath} under a three-term reward:
\begin{equation}
    R(Y, X) =
    R_{\text{fmt}}(Y)
    +
    R_{\text{match}}(Y, Y^\star)
    +
    R_{\text{judge-as-reward}}(Y, V_t^\star;\, p_{\bar\theta}(\cdot|\textsc{judge},\cdot)),
    \label{eq:vlm_reward}
\end{equation}
comprising a format term (JSON schema validity) and a field-match term (BLEU-1 for text fields, MAE for duration prediction, and verdict correctness in \textsc{judge}).
For the \textsc{pred} task, we add the third term $R_{\text{judge-as-reward}}$, where a frozen copy $p_{\bar\theta}$ operating in \textsc{judge} mode receives the predicted specification $(c^{\text{delta}}_t, e_t, a_t)$ together with the \emph{real} end frames $V_t^\star$ and returns an accept/reject verdict as reward.
Since the verifier is jointly trained alongside the planner under the same schema, it directly serves as a grounded reward model for planning, providing visual-semantic supervision without any external reward model.
Reward details and prompt templates are provided in Appendix~\ref{apx:vlm}.

\vspace{-0.2cm}
\subsection{Action-grounded Reward Alignment}\label{subsec:rl}

\paragraph{Forward-Process Policy Optimization on Segment Rollouts}
The distilled generator $p_\psi$ operates in a few-step regime, making reverse-process likelihood gradients intractable.
We therefore optimize the forward process following DiffusionNFT~\citep{zheng2025diffusionnft,wang2026worldcompass,zhang2026astrolabe}, and tailor the rollout to our action-grounded segment structure.
At each iteration, we perform a self-forced prefix rollout, freeze the KV cache, and draw $G$ candidate segments $\{V_t^{(i)}\}_{i=1}^G$ that share the prefix and differ only within one action-grounded segment.
With group-centered advantage $A_i = R_i - \tfrac{1}{G}\sum_j R_j$ and normalized weight $\tilde{r}_i = \text{clip}(A_i/A_\text{max})/2 + 0.5$, we train a LoRA~\citep{hu2022lora} adapter on top of $p_\psi$ via
\begin{equation}
    \mathcal{L}_{\text{NFT}}(\psi) =
    \mathbb{E}_{t, \mathcal{H}_{t-1}, s_t, a_t}
    \left[
    \tilde{r}_i\,\|p_\psi^+ - \mathbf{u}_{\text{target}}\|_2^2
    +
    (1-\tilde{r}_i)\,\|p_\psi^- - \mathbf{u}_{\text{target}}\|_2^2
    \right],
\end{equation}
where $p_\psi^\pm = (1 \mp \beta)\,p_{\psi_\text{old}} \pm \beta\, g_\psi$ are DiffusionNFT's implicit positive and negative policies~\citep{zheng2025diffusionnft}, built from the old policy $p_{\psi_\text{old}}$ and the current LoRA-adapted prediction $g_\psi$.
Rewards are computed on segment-local samples conditioned on $(s_t,\ a_t)$, which localizes credit assignment to the segment-$t$ trajectory and mitigates cross-segment leakage.

\paragraph{VLM-driven Composite Reward}
We define a composite segment-level reward for reinforcement post-training:
\begin{equation}
    R(V_t, (s_t, a_t)) =
    R_{\text{verdict}}(V_t, (s_t, a_t);\, p_{\bar\theta})
    +
    R_{\text{VideoAlign}}(V_t, (s_t,\ a_t))
    +
    R_{\text{HPS}}(V_t, (s_t,\ a_t)),
    \label{eq:reward}
\end{equation}
where $R_{\text{VideoAlign}}$~\citep{liu2025improving} and $R_{\text{HPS}}$~\citep{ma2025hpsv3} are different reward models based on pretrained VLMs for human preference alignment.
$R_{\text{verdict}}$ provides an \emph{agentic verdict}, in which we query the frozen verifier $p_{\bar\theta}(\cdot|\textsc{judge},\cdot)$ with $(V_t, (s_t, a_t))$, extract per-field agreement $(m^c_t, m^e_t, m^a_t)$ as Equation~\ref{eq:vlm_schemas}, and set $R_{\text{verdict}} = \tfrac{1}{3}(m^c_t + m^e_t + m^a_t)$.
Since $p_{\bar\theta}$ shares the same schema as the inference verifier $\phi_\theta$, Equation~\ref{eq:reward} directly optimizes acceptance under the contract that will later gate the rollout, turning the action specification from a soft prompt into a trainable target.
To guard against reward hacking, we (i) keep $p_{\bar\theta}$ disjoint from the held-out evaluation judges, (ii) use $R_\text{VideoAlign}$ and $R_\text{HPS}$ to penalize trivial spec-matching, and (iii) report held-out evaluation metrics in Section~\ref{sec:exp}.

\vspace{-0.2cm}
\section{Action-Grounded Video Dataset}\label{sec:dataset}

\begin{figure}[t]
    \begin{center}
    \includegraphics[width=\textwidth]{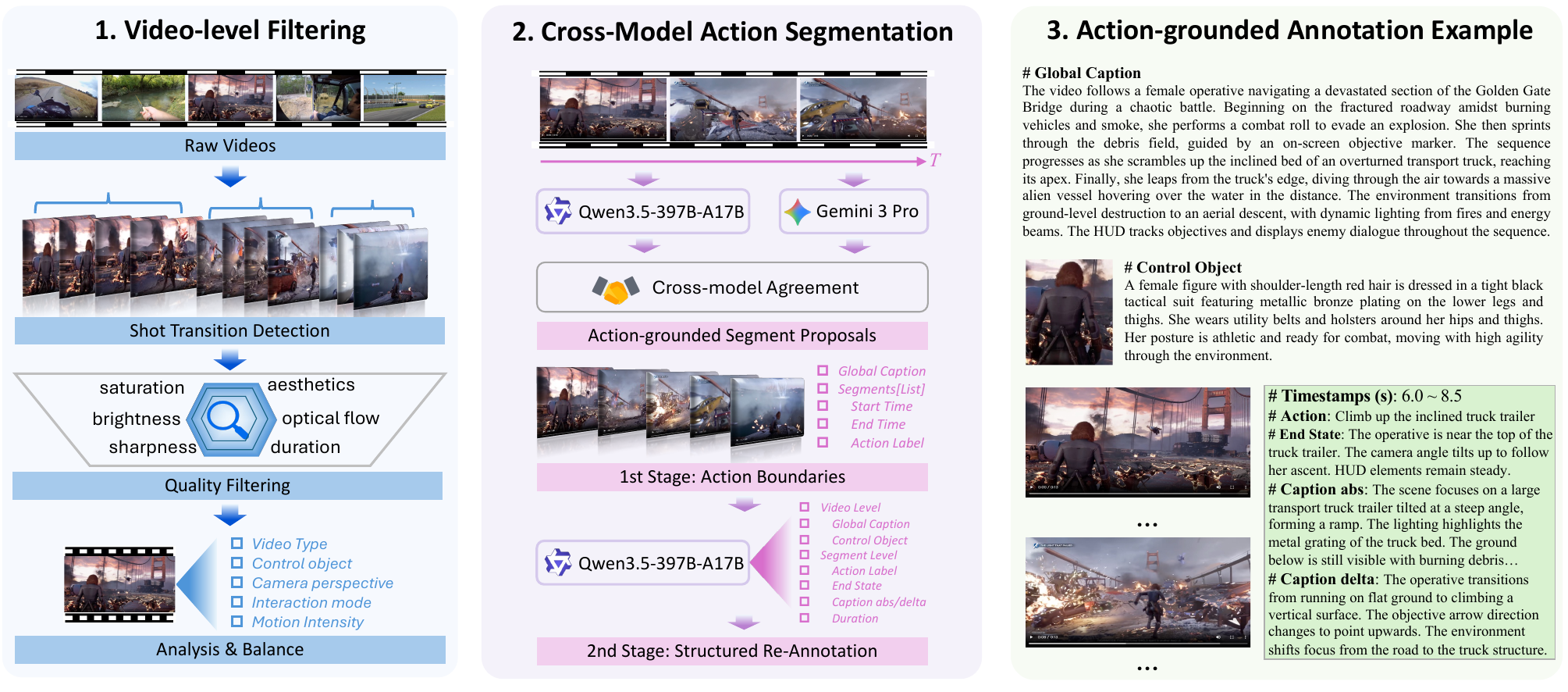}
    \end{center}
    \vspace{-0.3cm}
    \caption{\textbf{Action-grounded Video Dataset Curation}. Raw videos pass through multi-stage quality and balance filtering, then a two-stage cross-model pipeline produces action-grounded segments and structured captions. The right panel shows a real annotation example.}
    \label{fig:dataset_pipeline}
\end{figure}

Most video generation datasets~\citep{nan2024openvid,ju2024miradata,li2025sekai,wang2025spatialvid,wen2025dynamicverse} focus on dense captioning and lack action-grounded control annotations, making them less suitable for world modeling.
To support the agentic formulation in Section~\ref{sec:method}, we carefully construct a large-scale action-grounded video dataset with over \textbf{400K} videos and \textbf{2M} segments, and detailed segment-level control and state transition annotations.

\paragraph{Video-level Filtering}
We collect raw videos from license-screened public and internal sources, and apply cascaded filters before action-grounded captioning.
We remove low-quality videos using visual quality and motion cues, discard videos with excessive overlays or shot transitions, and retain clips with a clear control object, minimal competing signals, and suitable agent-centric viewpoints.
This reduces the corpus from 11.9M to 6.2M, then 3.7M, and finally to 700K videos for annotation.

\paragraph{Action-grounded Annotation}
As illustrated in Figure~\ref{fig:dataset_pipeline}, the filtered 700K videos are then annotated by a two-stage cross-model pipeline that jointly produces action boundaries and structured descriptions.
In the first stage, two strong VLMs, Qwen3.5-397B-A17B~\citep{qwen35blog} and Gemini 3~\citep{comanici2025gemini}, independently predict per-segment tuples of (\texttt{action\_label}, \texttt{start\_time}, \texttt{end\_time}).
Segments with large timestamp disagreements are dropped, segments shorter than 0.5 seconds or longer than 10 seconds are also discarded, and the surviving segments are temporally adjusted to tile each video without gaps.
In the second stage, the agreed timestamps are used as priors in Qwen3.5 to re-identify actions and produce final annotations, including video-level fields (\texttt{global\_caption}, \texttt{control\_object}) and segment-level tuples (\texttt{action\_label}, \texttt{caption\_abs}, \texttt{caption\_delta}, \texttt{end\_state}, \texttt{start\_time}, \texttt{end\_time}).
Here, \texttt{caption\_abs} describes the segment in isolation, \texttt{caption\_delta} captures visual and behavioral changes relative to the previous segment, and \texttt{end\_state} records the resulting environmental state after the action completes.
This process yields \textbf{400K videos} and \textbf{2M action-grounded segments}.
These annotations instantiate the shared protocol consumed by the VLM planner and the causal DiT generator in Section~\ref{sec:method}, providing a common interface for reasoning and generation rather than a learned alignment.
The final videos average \textbf{20 seconds} and \textbf{five segments} each, with annotation details and dataset statistics provided in Appendix~\ref{apx:dataset}.

\section{Experiments}\label{sec:exp}

\vspace{-0.1cm}

\subsection{Experimental Setup}\label{subsec:setup}

\vspace{-0.1cm}

\paragraph{Implementation Details}
The causal DiT generator $p_\psi$ is initialized from Wan2.1-T2V-14B~\citep{wan2025wan} and fully fine-tuned at 480P on the proposed dataset in Section~\ref{sec:dataset}, using two-stage teacher forcing and self forcing in Section~\ref{subsec:dit}.
The VLM planner and verifier $\pi_\theta / \phi_\theta$ are initialized from Qwen3-VL-2B-Instruct~\citep{bai2025qwen3} and fine-tuned with rank 16 LoRA adapters under the two-stage SFT and GRPO protocol in Section~\ref{subsec:vlm}.
In inference, the distilled causal DiT performs block-wise generation with $3$ latents per block and $4$ denoising steps per block.
We set the attention sink size to $3$ and the sliding window size to $9$, so the KV cache stores tokens for $12$ latent frames plus one end-state latent frame per completed segment.
The rollout allows up to $K{=}2$ re-generation attempts before accepting the segment with a failure flag.
To improve memory efficiency, we apply gradient checkpointing~\citep{chen2016training}, BF16 mixed precision~\citep{kalamkar2019study}, FSDP~\citep{zhao2023pytorch}, and Ulysses-style sequence parallelism (SP)~\citep{rasley2020deepspeed}.
See Appendix~\ref{apx:impl} for more implementation and training details.

\vspace{-0.1cm}

\paragraph{Baselines and Evaluation Metrics}
We conduct quantitative comparisons with several recent strong long-video generation baselines, including
Infinity-RoPE~\citep{yesiltepe2025infinity}, Rolling Sink~\citep{li2026rolling}, Krea~\citep{krea_realtime_14b}, LongCat-Video~\citep{team2025longcat}, and Helios~\citep{yuan2026helios}.
All models have been distilled to support a few-step denoising.
Following previous evaluation protocols~\citep{huang2024vbench,yuan2026helios}, we report four metrics, including (1) \textbf{caption alignment} via ViCLIP similarity~\citep{wang2023internvid} between each segment and its caption, (2) \textbf{imaging quality} via the VBench~\citep{huang2024vbench} predictor, (3) \textbf{semantic drift} as the change in caption alignment between the first and last $15\%$ of the rollout, and (4) \textbf{visual drift} as the corresponding change in visual quality.
All methods are evaluated on the same held-out inputs, consisting of a global caption, per-segment action labels, and durations.
Since baselines do not expose a planner, we provide them with the ground-truth segment-level structured captions with $(c^{\text{delta}}_t, e_t)$ at each boundary, giving them the strongest dynamic text conditioning available under our annotation schema.
In contrast, \name{} receives only the shared global caption, action labels, and segment durations for fair comparison, and its VLM planner predicts $(c^{\text{delta}}_t, e_t)$ online from rollout history, while the verifier checks each realized segment during generation.

\subsection{Comparison Results}\label{subsec:main}

\begin{table*}[t]
    \centering
    \caption{\textbf{Quantitative Comparison} on test prompts under two horizons of $241$ frames (\textbf{15s}) and $961$ frames (\textbf{60s}). The \tighthl{first}{\ \textbf{best}\ }, \tighthl{second}{\ \underline{second-best}\ }, and \tighthl{third}{\ third-best\ } results are highlighted for clarity.}
    \label{tab:main_results}
    \renewcommand\arraystretch{1.2}
    \resizebox{\textwidth}{!}{

    \begin{tabular}{l|CC|CC|CC|CC}
        \toprule

        & \multicolumn{2}{c}{\textbf{$\uparrow$ Caption Align.}}
        & \multicolumn{2}{c}{\textbf{$\uparrow$ Imaging Qual.}}
        & \multicolumn{2}{c}{\textbf{$\downarrow$ Semantic Drift}}
        & \multicolumn{2}{c}{\textbf{$\downarrow$ Visual Drift}} \\

        \cmidrule(lr){2-3} \cmidrule(lr){4-5} \cmidrule(lr){6-7} \cmidrule(lr){8-9}

        & 15s & 60s & 15s & 60s & 15s & 60s & 15s & 60s \\

        \midrule

        Rolling Sink~\citep{li2026rolling}
        & 0.1450 & 0.1205
        & 0.6720 & 0.5520
        & 0.0295 & 0.0795
        & 0.0428 & 0.0585 \\

        Infinity-RoPE~\citep{yesiltepe2025infinity}
        & 0.1485 & 0.1235
        & 0.6850 & 0.5650
        & 0.0268 & 0.0728
        & 0.0395 & 0.0532 \\

        Helios~\citep{yuan2026helios}
        & 0.1508 & 0.1263
        & 0.7048 & \cellcolor{third}{0.6369}
        & \cellcolor{third}{0.0212} & 0.0863
        & \cellcolor{third}{0.0331} & \cellcolor{third}{0.0447} \\

        LongCat-Video~\citep{team2025longcat}
        & \cellcolor{third}{0.1608} & \cellcolor{second}{\underline{0.1529}}
        & \cellcolor{first}{\textbf{0.7604}} & 0.5395
        & \cellcolor{first}{\textbf{0.0196}} & \cellcolor{third}{0.0652}
        & 0.0386 & 0.0831 \\

        Krea~\citep{krea_realtime_14b}
        & \cellcolor{second}{\underline{0.1667}} & \cellcolor{third}{0.1274}
        & \cellcolor{third}{0.7358} & \cellcolor{second}{\underline{0.7125}}
        & 0.0302 & \cellcolor{second}\underline{{0.0450}}
        & \cellcolor{second}{\underline{0.0288}} & \cellcolor{second}{\underline{0.0410}} \\

        \cellcolor{mygray}{\textbf{\name{}}}
        & \cellcolor{first}{\textbf{0.1848}} & \cellcolor{first}{\textbf{0.1676}}
        & \cellcolor{second}{\underline{0.7418}} & \cellcolor{first}{\textbf{0.7413}}
        & \cellcolor{second}{\underline{0.0201}} & \cellcolor{first}{\textbf{0.0372}}
        & \cellcolor{first}{\textbf{0.0161}} & \cellcolor{first}{\textbf{0.0382}} \\

        \bottomrule
    \end{tabular}

    }
    \vspace{-0.2cm}
\end{table*}

\begin{figure}[t]
    \begin{center}
    \includegraphics[width=\textwidth]{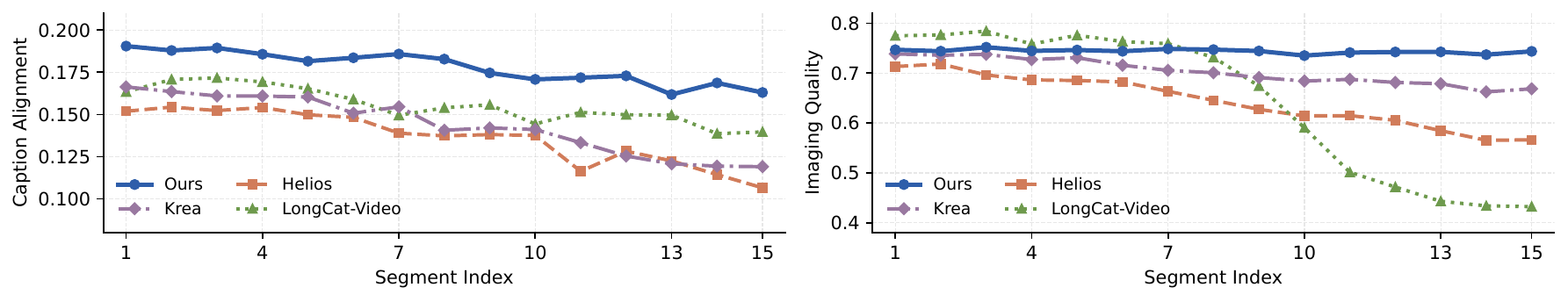}
    \end{center}
    \vspace{-0.3cm}
    \caption{\textbf{Drift over Time}. Unlike Table~\ref{tab:main_results}, which evaluates each full rollout, caption alignment (left) and imaging quality (right) are computed per segment over $15$ segments, against each segment's structured caption and its frame-level perceptual quality, respectively.}
    \label{fig:drift}
\end{figure}

\begin{figure}[t]
    \begin{center}
    \includegraphics[width=\textwidth]{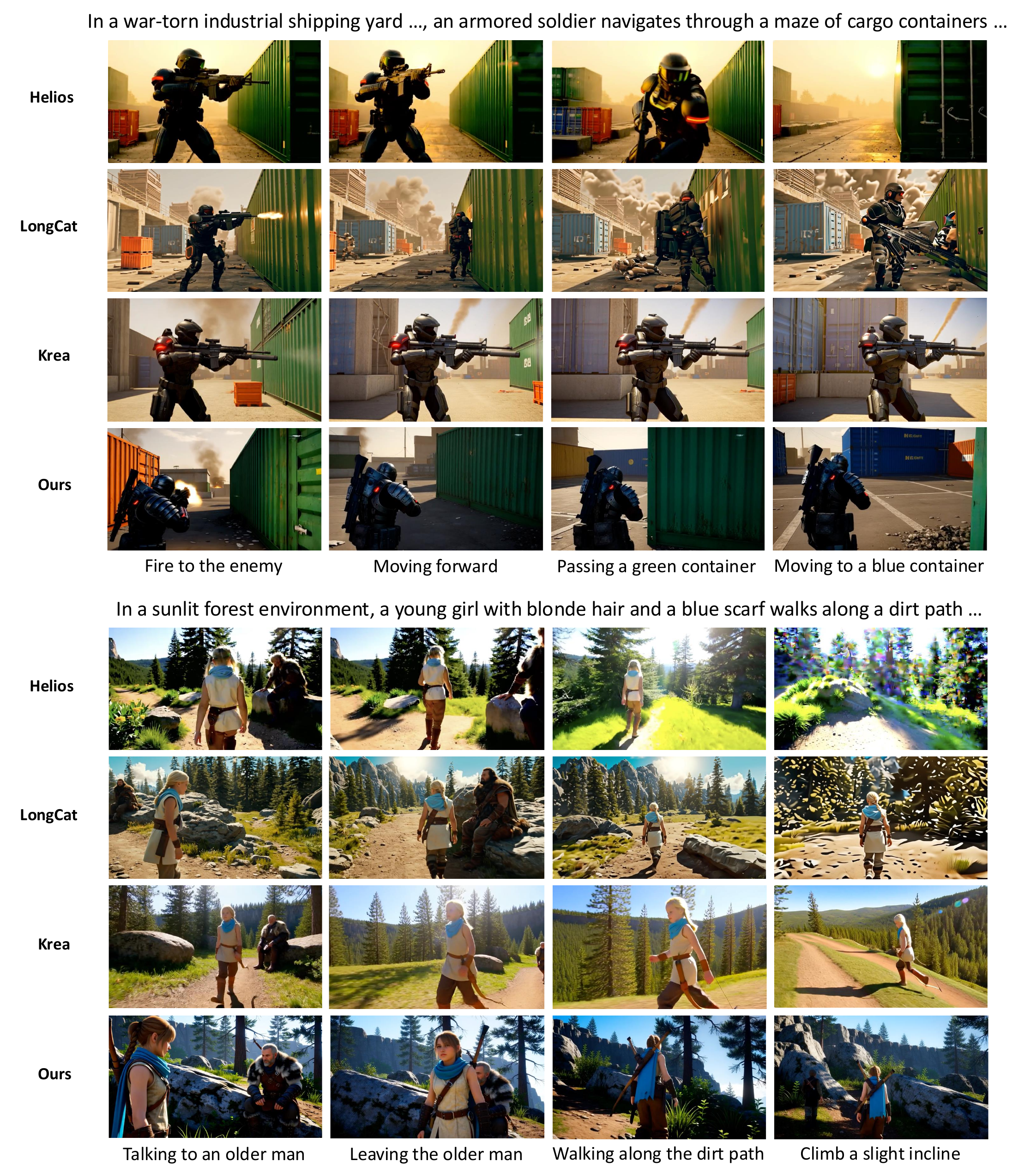}
    \end{center}
    \vspace{-0.4cm}
    \caption{\textbf{Qualitative Comparison} under the same global caption (top) and per-segment action labels (bottom). More visualization results are provided in Appendix~\ref{apx:results}.}
    \label{fig:main}
    \vspace{-0.4cm}
\end{figure}

\paragraph{Quantitative Comparison}

By disentangling reasoning and generation, \name{} demonstrates stronger robustness as the rollout horizon increases.
As shown in Table~\ref{tab:main_results}, it achieves the best results on all four metrics at $961$ frames (60s) and remains among the top two at $241$ frames (15s).
More importantly, \name{} trails the strongest baseline on imaging quality and semantic drift at 15s but leads on all four metrics at 60s, suggesting that the benefit of \name{} is not a short-term quality gain but a reduction of accumulated error.
The improvement in visual drift further supports that structured action specifications and closed-loop verification help prevent perceptual collapse when generation is repeatedly extended across many segments.

\paragraph{Drift over Time}
We further analyze per-segment metrics in Figure~\ref{fig:drift}, with segments aligned to the action specifications.
Baselines degrade at different rates: Krea preserves early visual quality but gradually loses alignment, Helios deteriorates in the second half, and LongCat-Video suffers a sharp imaging-quality drop in later segments.
LongCat-Video extends videos by bidirectional video-to-video continuation and is not trained on its own long-horizon rollouts as in self forcing, so its errors accumulate faster as the horizon grows.
In contrast, \name{} degrades the least across the full trajectory.
Together with the 15s-to-60s gap in Table~\ref{tab:main_results}, this indicates that our gains come from suppressing per-step drift, rather than from improving only the first few generated segments.

\paragraph{Qualitative Comparison}
Figure~\ref{fig:main} visualizes multi-segment rollouts from the same prompt across baselines and \name{}.
Krea maintains strong early visual quality but often falls into repetitive motion or inconsistent state transitions, while Helios and LongCat-Video drift as the horizon grows.
\name{} remains aligned with the structured action specifications across segments and can recover from mid-rollout alignment errors.
Additional visualization results are provided in Appendix~\ref{apx:results}.

\subsection{Ablation Study and Analysis}\label{subsec:ablation}

\begin{table*}[t]
    \centering
    \caption{\textbf{Ablation Study} of \name{}.
    Each row replaces one design choice, and (c2) and (d2) are 60s only. The bottom row is the full \name{} from Table~\ref{tab:main_results}. Cells are shaded by relative degradation against the full \name{}: \tighthl{red!8}{\ mild\ } ($2{-}15\%$), \tighthl{red!20}{\ moderate\ } ($15{-}50\%$), \tighthl{red!35}{\ severe\ } ($>50\%$).
    }
    \label{tab:ablation}
    \renewcommand\arraystretch{1.3}
    \resizebox{\textwidth}{!}{

    \begin{tabular}{l|CC|CC|CC|CC}
        \toprule

        & \multicolumn{2}{c}{\textbf{$\uparrow$ Caption Align.}}
        & \multicolumn{2}{c}{\textbf{$\uparrow$ Imaging Qual.}}
        & \multicolumn{2}{c}{\textbf{$\downarrow$ Semantic Drift}}
        & \multicolumn{2}{c}{\textbf{$\downarrow$ Visual Drift}} \\

        \cmidrule(lr){2-3} \cmidrule(lr){4-5} \cmidrule(lr){6-7} \cmidrule(lr){8-9}

        & 15s & 60s & 15s & 60s & 15s & 60s & 15s & 60s \\

        \midrule

        (a) Plain text conditioning (\texttt{caption\_abs} only)
        & \cellcolor{red!20}0.1350 & \cellcolor{red!20}0.1080
        & \cellcolor{red!8}0.6800 & \cellcolor{red!20}0.5950
        & \cellcolor{red!20}0.0250 & \cellcolor{red!35}0.0950
        & \cellcolor{red!35}0.0380 & \cellcolor{red!20}0.0560 \\

        (b) w/o action-grounded RL
        & \cellcolor{red!20}0.1545 & \cellcolor{red!20}0.1215
        & 0.7330 & 0.7265
        & \cellcolor{red!20}0.0265 & \cellcolor{red!20}0.0540
        & \cellcolor{red!8}0.0180 & \cellcolor{red!8}0.0420 \\

        (c1) Offline planning (no planner \& verifier)
        & \cellcolor{red!8}0.1700 & \cellcolor{red!8}0.1510
        & 0.7400 & \cellcolor{red!8}0.7180
        & \cellcolor{red!8}0.0207 & \cellcolor{red!20}0.0475
        & \cellcolor{red!20}0.0240 & \cellcolor{red!8}0.0405 \\

        (c2) Offline planning + verifier (no planner)
        & $-$ & \cellcolor{red!8}0.1573
        & $-$ & 0.7291
        & $-$ & \cellcolor{red!20}0.0441
        & $-$ & \cellcolor{red!8}0.0398 \\

        (d1) Same-spec. noise resampling
        & \cellcolor{red!8}0.1795 & \cellcolor{red!8}0.1618
        & 0.7425 & 0.7395
        & \cellcolor{red!8}0.0210 & \cellcolor{red!8}0.0388
        & 0.0158 & 0.0388 \\

        (d2) No re-generation ($K{=}0$)
        & $-$ & \cellcolor{red!8}0.1602
        & $-$ & 0.7368
        & $-$ & \cellcolor{red!8}0.0402
        & $-$ & \cellcolor{red!8}0.0393 \\

        \midrule

        \rowcolor{mygray}
        \name{} (full)
        & 0.1848 & 0.1676
        & 0.7418 & 0.7413
        & 0.0201 & 0.0372
        & 0.0161 & 0.0382 \\

        \bottomrule
    \end{tabular}

    }
\end{table*}

\paragraph{Action Specification Protocol}
Table~\ref{tab:ablation}(a) replaces structured action specifications with plain text conditioning, where the generator receives only the per-segment caption $c_t^{\text{abs}}$.
Without the structured contract, all four metrics degrade at both horizons, most severely on the drift metrics, and 60s imaging quality drops far more than in any other ablation.
Long-horizon visual quality thus stems mainly from the structured fields themselves: the relative change $c^{\text{delta}}_t$ and the explicit end state $e_t$ tell the generator what to change and where each segment should stop, instead of re-describing the full scene in every segment, so the generator only needs to render what the specification states.
Structured fields are hence not auxiliary metadata for generation, but the core interface for planning visible state transitions and for providing the verifier with a checkable contract.

\paragraph{Reward Alignment}
Table~\ref{tab:ablation}(b) removes the action-grounded RL stage and trains the generator only with teacher forcing and self forcing.
The main degradation appears in semantic alignment: caption alignment drops and semantic drift worsens at both horizons, while visual quality changes only mildly.
Verifier-derived rewards thus chiefly improve specification following and suppress semantic drift, complementing sparse inference-time interventions, while long-horizon visual quality is largely carried by the specification protocol in (a).

\paragraph{Offline vs. Online}
Table~\ref{tab:ablation}(c1) replaces the closed sense-plan-act-verify loop with offline planning, where ground-truth action specifications are provided for all segments, and no verification or refinement happens during rollout.
The open-loop variant stays close to the full \name{} on caption alignment and imaging quality, but shows moderate gaps on visual drift at 15s and on semantic drift at 60s.
Table~\ref{tab:ablation}(c2) adds the verifier back on top of a full plan frozen before rollout, so a rejected segment can only be resampled under the same specification.
The verifier alone closes only part of the gap in caption alignment and semantic drift.
A frozen plan can reject segments that violate it, but only online re-planning can revise future transitions once the realized state deviates, preventing a single deviation from propagating to all later segments.

\paragraph{Re-generation Strategy}
Table~\ref{tab:ablation}(d1) replaces planner-side specification refinement with noise resampling under the same conditions, keeping the verifier and budget $K$ unchanged.
While resampling keeps visual quality on par by exploiting the residual stochasticity of the few-step generator, caption alignment still drops consistently.
This shows that failures caused by incorrect or incomplete specifications require targeted planner edits, not repeated sampling under unchanged conditioning.
Table~\ref{tab:ablation}(d2) disables re-generation entirely, so every segment is generated exactly once, matching the sampling budget of the baselines.
This variant still outperforms every baseline in Table~\ref{tab:main_results} on all four 60s metrics, indicating that the structured specification and online planning account for most of the gain, while re-generation further refines it.

\begin{figure}[t]
    \begin{center}
    \includegraphics[width=\textwidth]{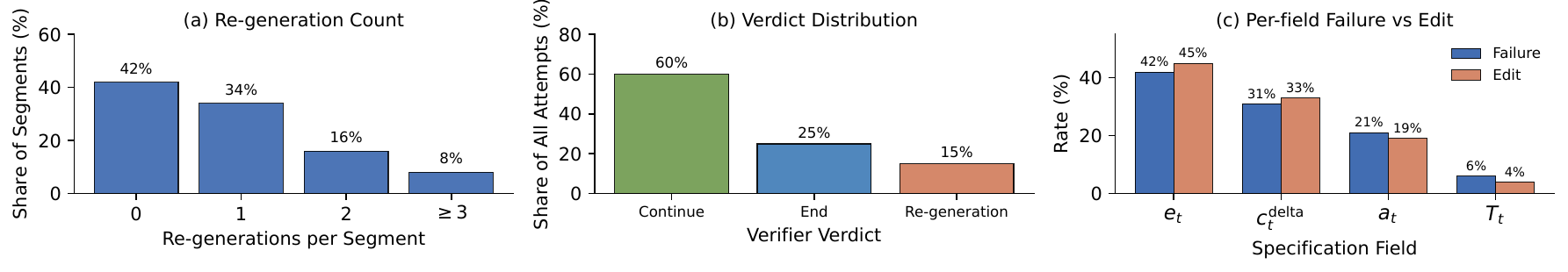}
    \end{center}
    \vspace{-0.4cm}
    \caption{\textbf{Closed-Loop Diagnostics}. (a) Per-segment re-generation count under an enlarged retry budget, used to select $K$. (b) Verifier verdict distribution across all attempts at $K{=}2$. (c) Per-field failure rate (verifier flag) and edit rate (planner refinement) over the specification fields $\{e_t, c^{\text{delta}}_t, a_t, T_t\}$.}
    \label{fig:verify}
\end{figure}

\paragraph{Closed-Loop Diagnostics}
Figure~\ref{fig:verify} analyzes the runtime behavior of the closed loop.
Under an enlarged retry budget, most segments require zero or one re-generation and only a small fraction need more than two, so we set $K{=}2$ in all other experiments.
Verdicts are dominated by \textsc{continue}, with fewer \textsc{re-generate} decisions, showing that the loop intervenes selectively.
Per-field diagnostics identify end state $e_t$ as the main failure source, followed by caption delta $c^{\text{delta}}_t$ and action label $a_t$, while duration $T_t$ rarely fails.
The planner's edit rate closely tracks the failure rate, suggesting targeted field updates rather than wholesale rewrites.
A module-level attribution of failures to the planner, generator, and verifier is provided in Appendix~\ref{apx:failure}.
We also test an off-the-shelf Qwen3-VL planner-verifier without our SFT-plus-GRPO training, and it often produces schema-invalid outputs and performs worse than the offline variant in Table~\ref{tab:ablation}(c1).

\section{Conclusion}\label{sec:conclu}

By externalizing high-level transition reasoning from pixel generation in video world modeling, we reformulate the problem as an \textbf{agentic process}.
We present \textbf{\name{}}, a closed-loop framework that couples a streaming VLM planner with a causal DiT generator through structured action specifications.
Both modules are trained on a carefully curated \textbf{action-grounded video dataset} and further coupled via \textbf{action-grounded reward alignment}.
Experiments demonstrate that \name{} enhances long-horizon fidelity and narrative continuity over prior methods.
We hope this agentic reasoning-generation paradigm can serve as a promising starting point toward general, controllable, and verifiable video world models.
Limitations and future work are discussed in Appendix~\ref{apx:limit}.

\section*{Acknowledgment}
This work was supported by the Peking University Education Foundation (No. 050621\_001).

\bibliographystyle{unsrt}
\bibliography{references}

\clearpage
\appendix
\raggedbottom
\section{Dataset Details}\label{apx:dataset}

\subsection{Dataset Statistics}

\begin{figure}[h]
    \begin{center}
    \includegraphics[width=\textwidth]{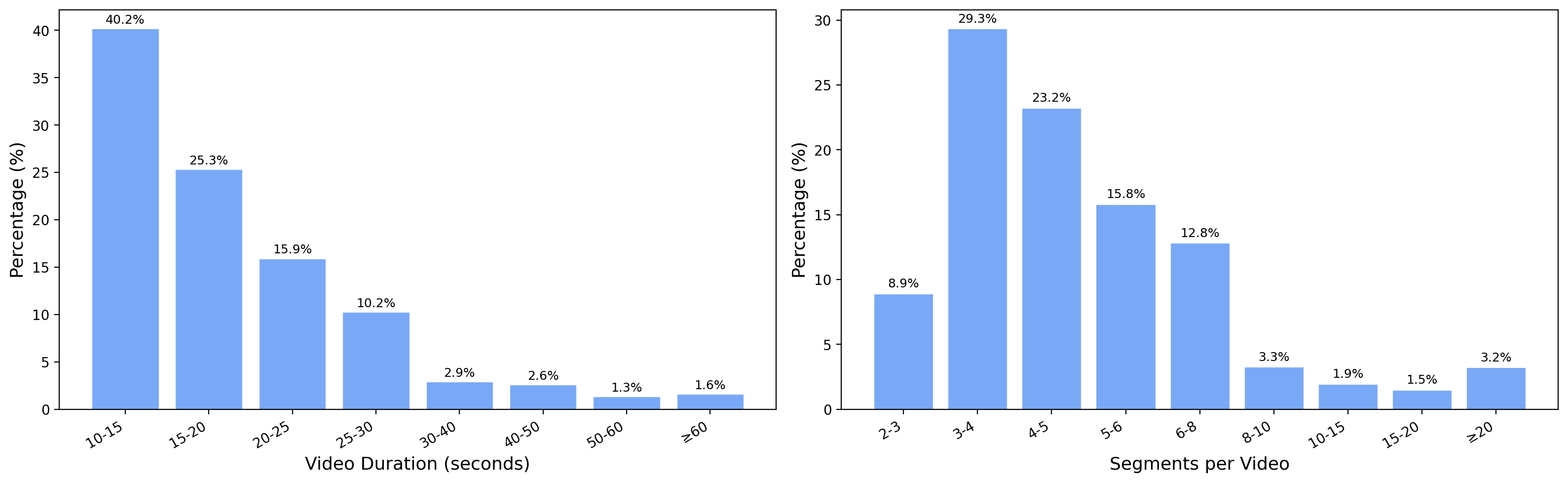}
    \end{center}
    \vspace{-0.2cm}
    \caption{\textbf{Video Duration and Segment Count Distributions.} Left: most videos are 10 to 25 seconds long, with a tail of longer clips. Right: most videos contain 3 to 6 segments, consistent with the average of about five action-grounded transitions per clip.}
    \label{fig:dataset_stats}
\end{figure}

Figure~\ref{fig:dataset_stats} shows the distribution of video durations and segment counts across the 400K-video corpus.
The majority of videos fall in the 10 to 25 second range, with a long tail extending beyond one minute, reflecting the diversity of activity lengths in the wild.
Segment counts per video are concentrated between 3 and 6, consistent with the average clip containing about five action-grounded transitions.

\begin{figure}[h]
    \begin{center}
    \begin{minipage}{0.45\textwidth}
        \includegraphics[width=\textwidth]{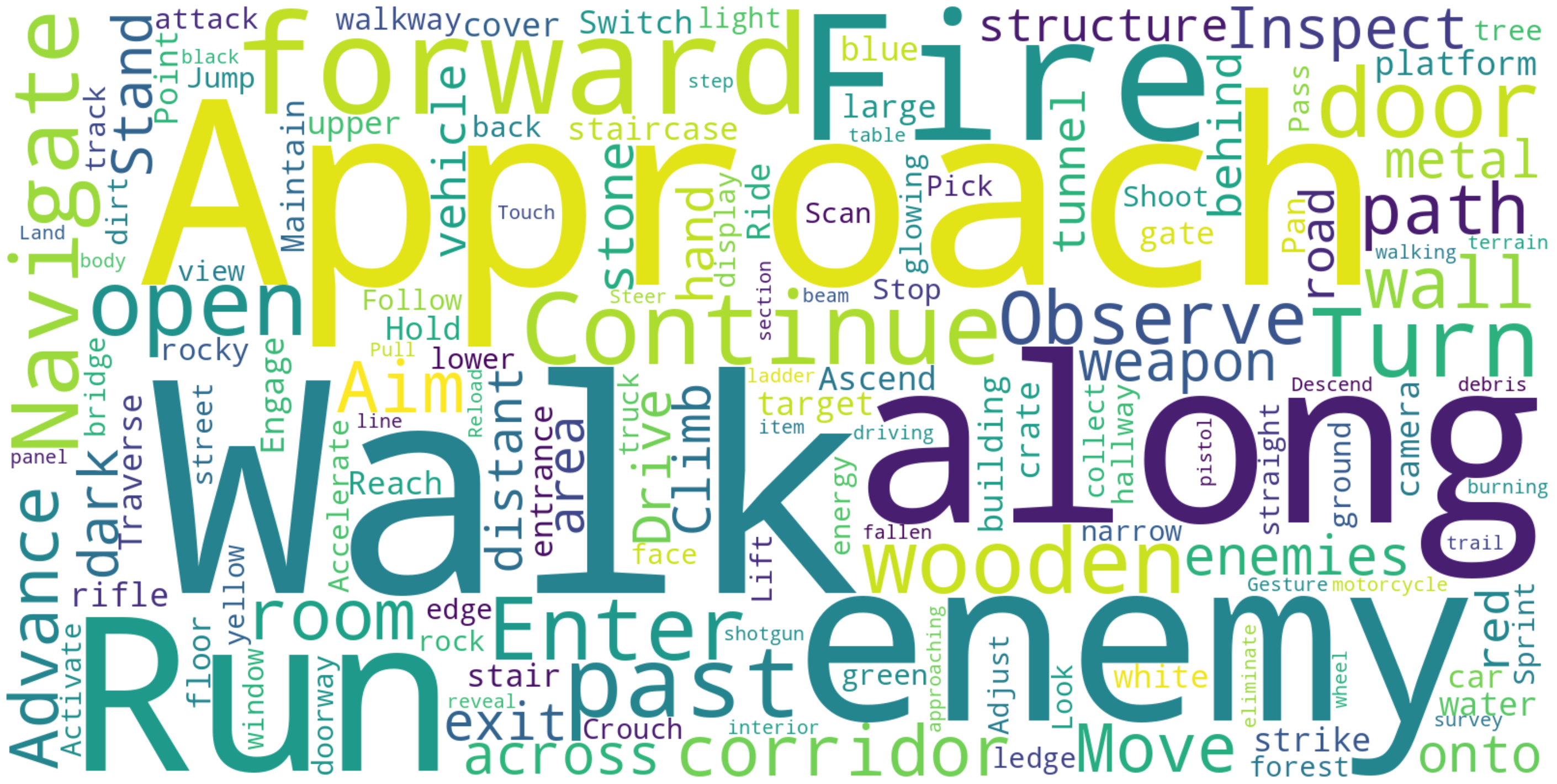}
        \small\centering \texttt{action\_label}
    \end{minipage}
    \begin{minipage}{0.45\textwidth}
        \includegraphics[width=\textwidth]{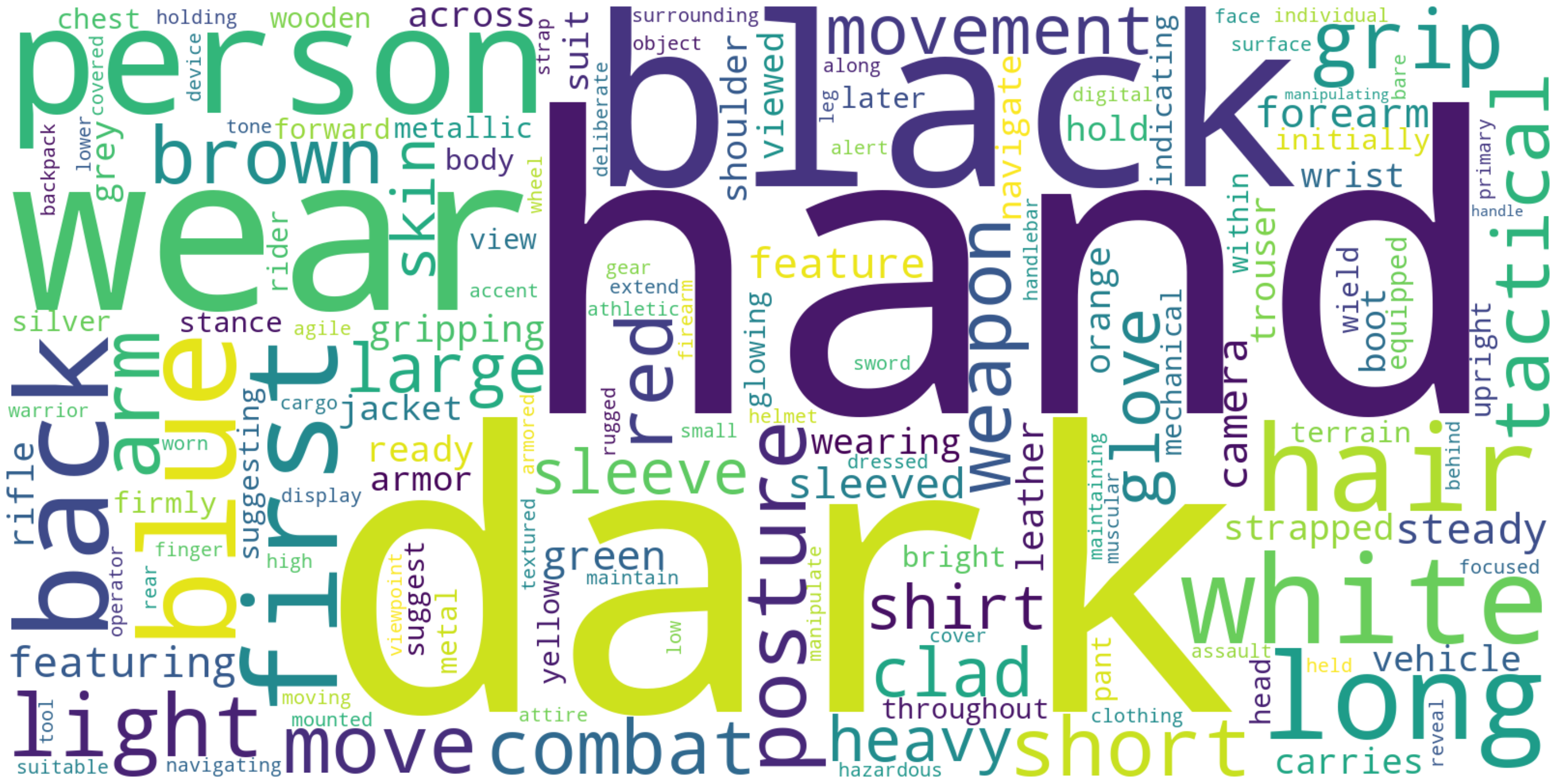}
        \small\centering \texttt{control\_object}
    \end{minipage}
    \vspace{0.2cm}
    \begin{minipage}{0.45\textwidth}
        \includegraphics[width=\textwidth]{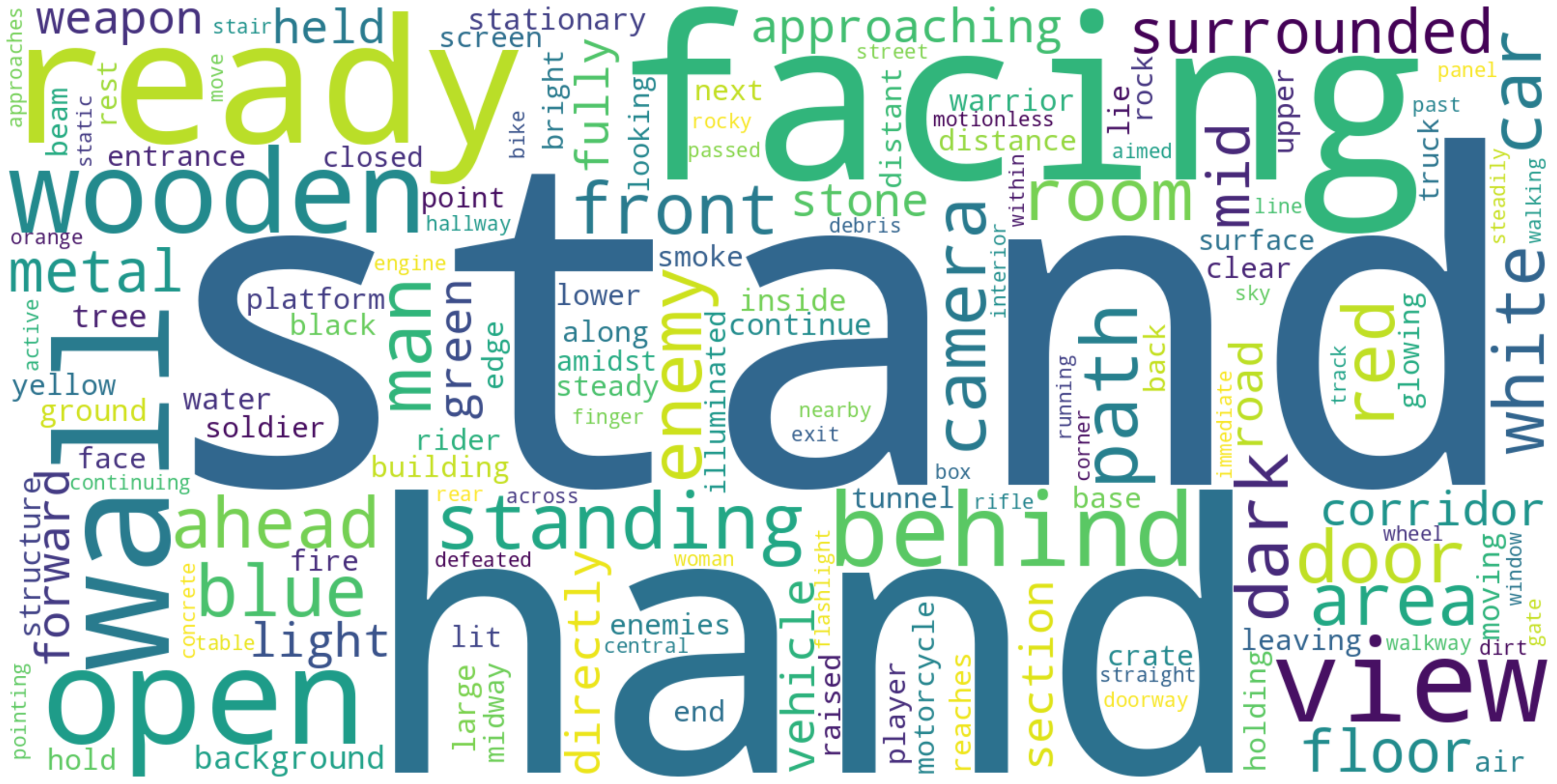}
        \small\centering \texttt{end\_state}
    \end{minipage}
    \begin{minipage}{0.45\textwidth}
        \includegraphics[width=\textwidth]{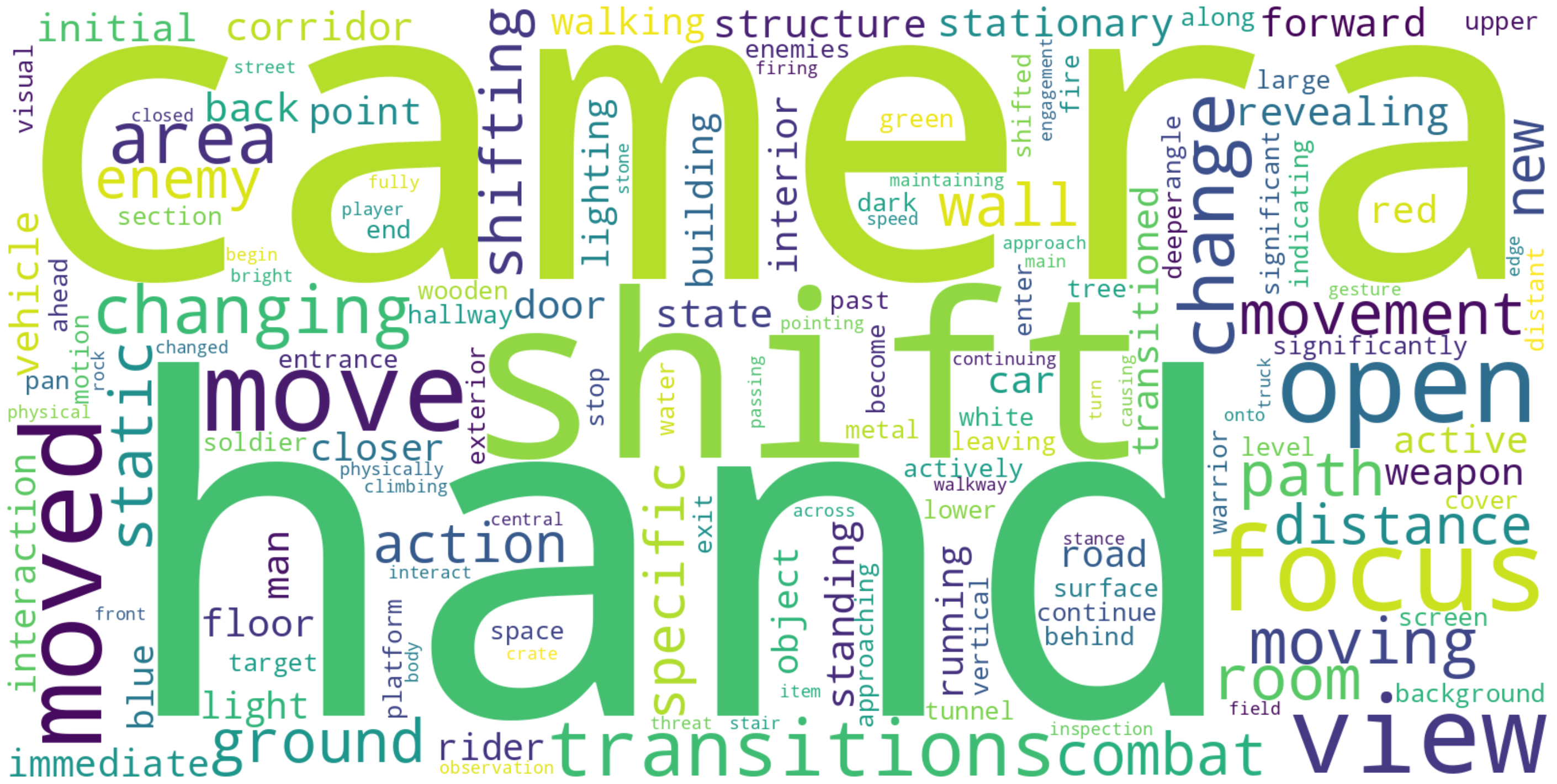}
        \small\centering \texttt{caption\_delta}
    \end{minipage}
    \end{center}
    \vspace{-0.2cm}
    \caption{\textbf{Annotation Field Word Clouds.} Each cloud visualizes the vocabulary of one contract field. \texttt{action\_label} spans diverse locomotion and interaction verbs. \texttt{control\_object} reflects the physical appearance of objects. \texttt{end\_state} describes verifiable post-action world configurations. \texttt{caption\_delta} captures inter-segment transitions through change-of-state language.}
    \label{fig:dataset_wordclouds}
\end{figure}

Figure~\ref{fig:dataset_wordclouds} visualizes the vocabulary of four annotation fields.
The \texttt{action\_label} cloud is dominated by locomotion and interaction verbs (\texttt{Walk}, \texttt{Run}, \texttt{Navigate}, \texttt{Approach}, \texttt{Fire}), indicating broad coverage of physically grounded behaviors.
The \texttt{control\_object} cloud centers on body-part and appearance descriptors (\texttt{hand}, \texttt{dark}, \texttt{wear}, \texttt{person}), reflecting that the dataset captures both human-centric and agent-centric perspectives.
The \texttt{end\_state} cloud features spatial and postural terms (\texttt{stand}, \texttt{facing}, \texttt{ready}, \texttt{room}, \texttt{path}), confirming that end states describe concrete, verifiable world configurations rather than abstract goals.
The \texttt{caption\_delta} cloud is dominated by change-of-state language (\texttt{shift}, \texttt{moved}, \texttt{transitions}, \texttt{change}, \texttt{camera}), showing that the delta field effectively captures inter-segment dynamics distinct from absolute descriptions.

\subsection{Annotation Examples}

\begin{figure}[H]
  \begin{center}
  \includegraphics[width=0.9\textwidth]{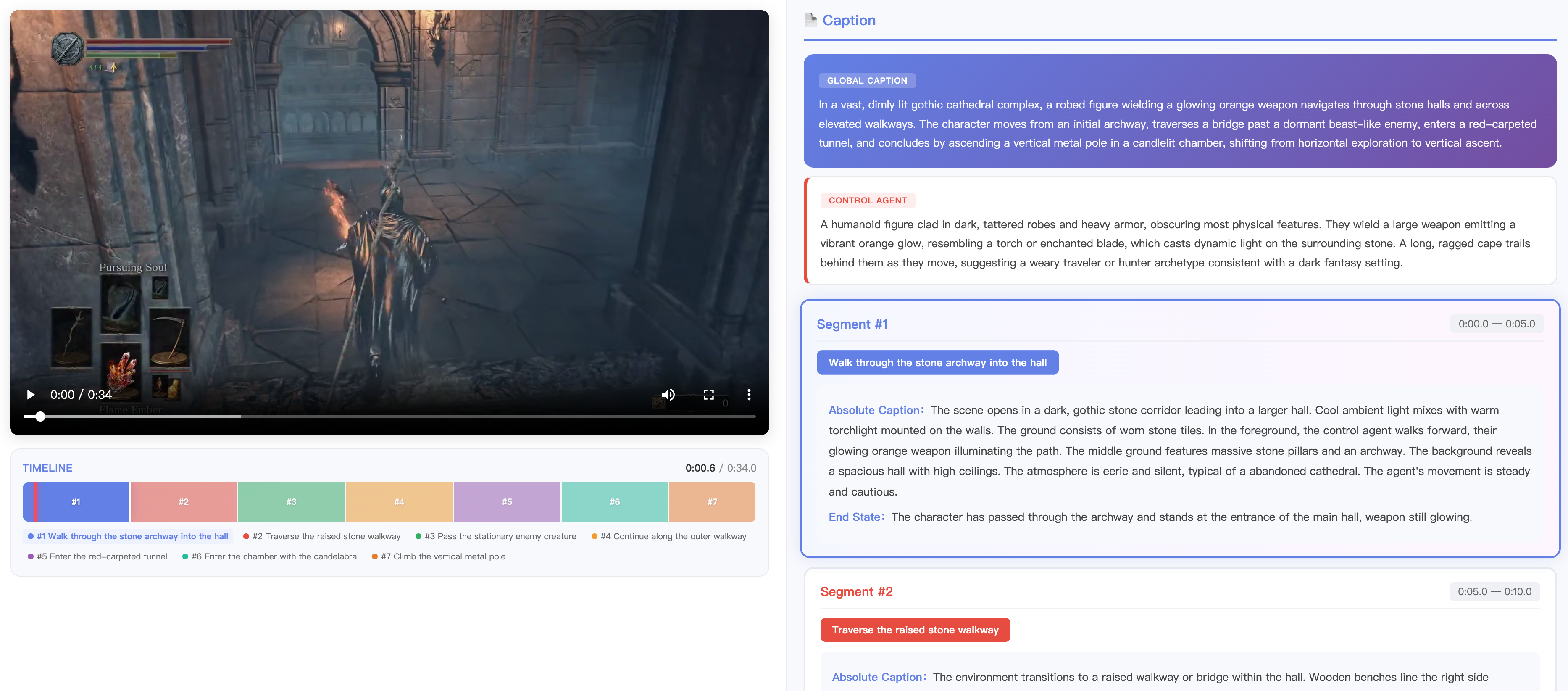}
  \vspace{0.2cm}
  \includegraphics[width=0.9\textwidth]{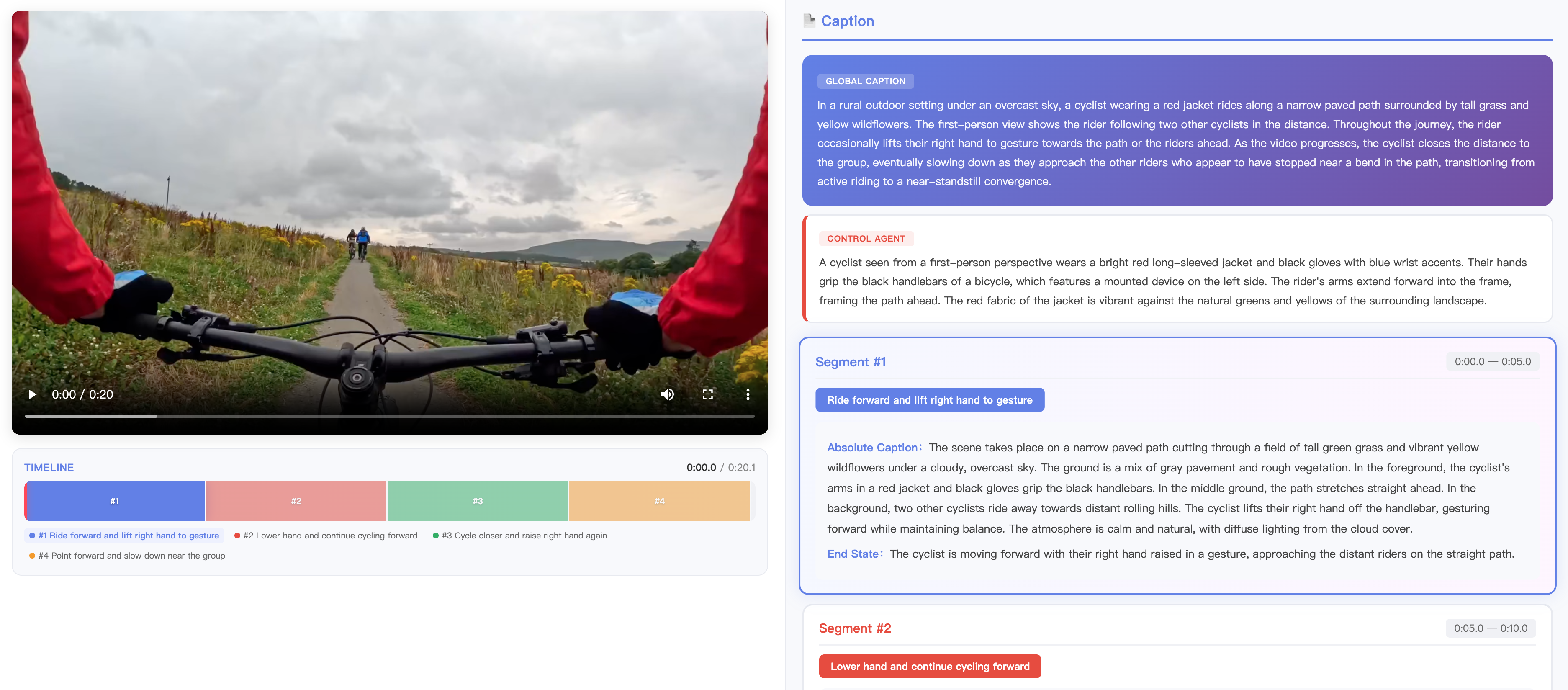}
  \vspace{0.2cm}
  \includegraphics[width=0.9\textwidth]{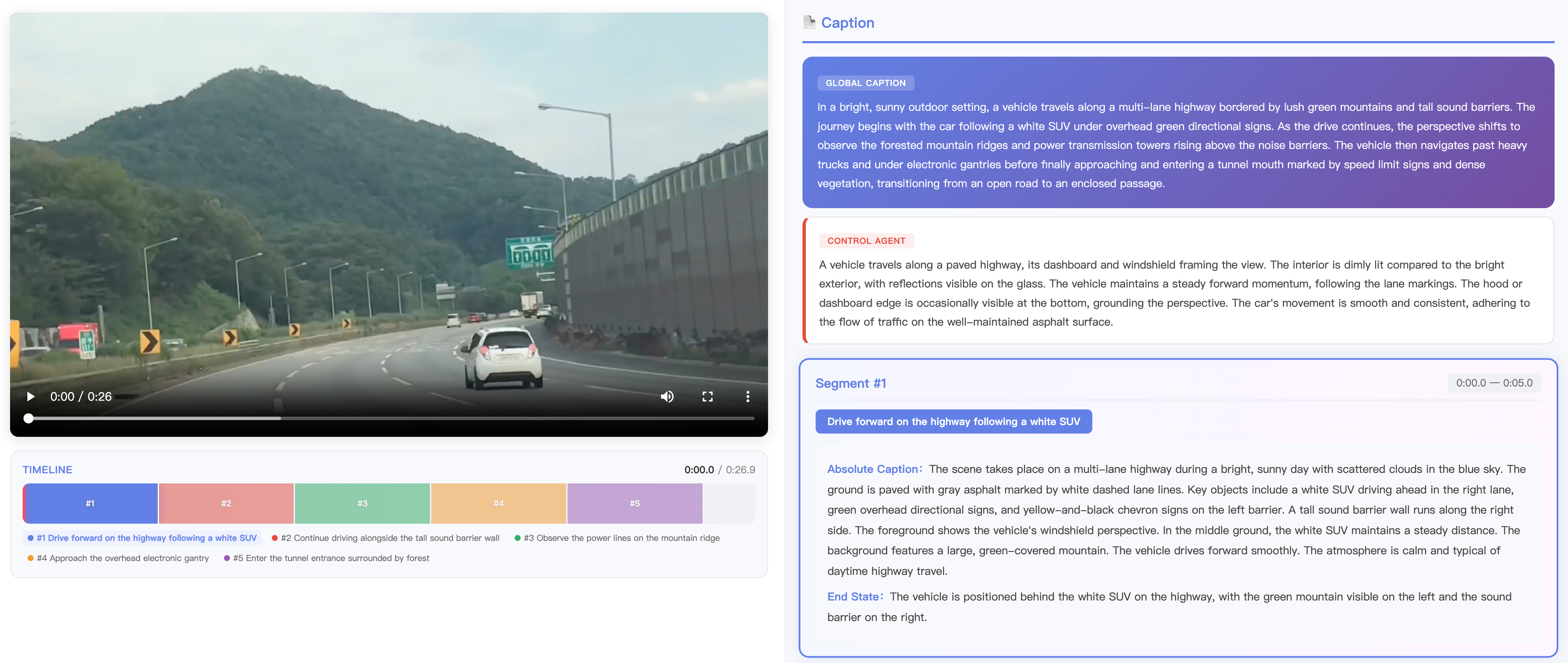}
  \end{center}
  \vspace{-0.5cm}
  \caption{\textbf{Dataset Annotation Examples.}
  Each example shows the segmented timeline, global caption, control object description, and per-segment action label, absolute caption, and end state.}
  \vspace{-0.5cm}
  \label{fig:dataset_examples}
\end{figure}

Figure~\ref{fig:dataset_examples} shows annotation examples spanning different domains in the dataset.
Each example displays the video timeline with color-coded action segments alongside the full annotation: a \textbf{global caption} describing the overall scenario, a \textbf{control object} description capturing the physical appearance of the primary actor, and per-segment fields including the \textbf{action label}, \textbf{absolute caption}, and \textbf{end state}.
The examples illustrate the diversity of the corpus: a third-person dark-fantasy game sequence with seven semantically distinct segments, a first-person cycling clip with four transitions capturing subtle gesture and motion changes, and a dashcam driving video with five segments following a highway route into a tunnel.
Across all three, the \textbf{end state} field provides a concrete, verifiable description of the world after each action completes, directly instantiating the contract interface consumed by the planner and verifier in \name{}.

\section{Implementation Details}\label{apx:impl}

\subsection{Closed-Loop Rollout Algorithm}\label{apx:alg}

Algorithm~\ref{alg:regen} gives the complete pseudocode for the \name{} inference loop described in Section~\ref{subsec:framework}.
At each segment step, the VLM planner $\pi_\theta$ predicts the next action specification, the causal DiT $p_\psi$ generates the corresponding video chunks autoregressively, and the verifier $\phi_\theta$ assesses the outcome once the predicted duration $T_t$ is reached.
A \textsc{continue} verdict means the action is still in progress, so the segment is extended by one more chunk and verified again.
An \textsc{end} verdict accepts the segment, and a \textsc{re-generate} verdict triggers specification refinement and a retry from the last accepted history.
Segments that still fail after $K$ retries are absorbed into the history with a failure flag so that the planner can adapt future actions accordingly.

\begin{algorithm}[h]
\caption{\name{} Closed-Loop Rollout}
\label{alg:regen}
\begin{algorithmic}[1]
\REQUIRE Initial frame $I_0$, global instruction $a_0$, max segments $T_{\max}$, retry budget $K$
\ENSURE Generated video $V$
\STATE $V \gets []$; $t \gets 1$
\STATE \textbf{Init:} $(c^{\text{abs}}_0, e_0, T_0) \gets \pi_\theta(I_0, a_0)$
\hfill $\triangleright$ absolute caption for first segment
\STATE $\mathcal{H}_0 \gets \mathrm{Summary}(a_0, c^{\text{abs}}_0, e_0)$
\WHILE{$t \leq T_{\max}$}
    \STATE \textbf{Plan:} $(c^{\text{delta}}_t, e_t, T_t, a_t) \gets \pi_\theta(\mathcal{H}_{t-1})$
    \hfill $\triangleright$ \textsc{pred} prompt
    \STATE $r \gets 0$
    \REPEAT
        \STATE $i \gets 1$; $\tau \gets 0$; $S_t \gets []$; $d_t \gets \textsc{continue}$
        \WHILE{$d_t = \textsc{continue}$}
            \STATE \textbf{Generate:} $V^{(i)}_t \gets p_\psi\bigl(c^{\text{delta}}_t, e_t, a_t,\ \mathcal{H}_{t-1},\ S_t\bigr)$
            \STATE Append $V^{(i)}_t$ to $S_t$; $\tau \gets \tau + \Delta\tau^{(i)}_t$; $i \gets i + 1$
            \IF{$\tau \geq T_t$}
                \STATE \textbf{Verify:} $(m^a, m^c, m^e, d_t) \gets \phi_\theta(S_t, c^{\text{delta}}_t, e_t, a_t,\ \mathcal{H}_{t-1})$
                \hfill $\triangleright$ \textsc{judge} prompt
            \ENDIF
        \ENDWHILE
        \IF{$d_t = \textsc{re-generate}$ \textbf{and} $r < K$}
            \STATE \textbf{Refine:} $(c^{\text{delta}}_t, e_t, T_t, a_t) \gets \pi_\theta^{\textsc{refine}}(c^{\text{delta}}_t, e_t, a_t,\ m^a, m^c, m^e,\ S_t)$
            \hfill $\triangleright$ revise failing fields
        \ENDIF
        \STATE $r \gets r + 1$
    \UNTIL{$d_t = \textsc{end}$ \textbf{or} $r > K$}
    \STATE Append $S_t$ to $V$
    \STATE $\mathcal{H}_t \gets \mathrm{Summary}(\mathcal{H}_{t-1},\ a_t,\ c^{\text{delta}}_t,\ e_t,\ S_t[-1])$
    \hfill $\triangleright$ text summary + last-frame anchor
    \STATE $t \gets t + 1$
\ENDWHILE
\RETURN $V$
\end{algorithmic}
\end{algorithm}

\subsection{Details of DiT Generator}\label{apx:dit}

\begin{figure}[H]
    \centering
    \fcolorbox{gray!50}{gray!5}{\begin{minipage}{0.96\textwidth}
    \small\textbf{DiT Structured Caption Template (per segment)}\\[3pt]
    \ttfamily\scriptsize
    \{global\_caption\}\par\vspace{2pt}
    \lbrack Control Object\rbrack: \{control\_object\}\par
    \lbrack Action\rbrack: \{action\_label\}\par
    \lbrack Environment\rbrack: \{caption\_abs\}\hfill\textrm{\textit{\scriptsize (first segment only)}}\par
    \lbrack Environment Change\rbrack: \{caption\_delta\}\hfill\textrm{\textit{\scriptsize (subsequent segments)}}\par
    \lbrack End State\rbrack: \{end\_state\}
    \end{minipage}}
    \caption{\textbf{Structured caption template for DiT cross-attention.} The template is shared across training and inference. Field values are sourced from action-grounded annotations during training and from the planner during inference. The action label is additionally fed into the action-FiLM modulation path independently of this textual caption.}
    \label{fig:dit_prompt}
\end{figure}

\subsubsection{Structured Caption Template}
The per-segment caption fed to the DiT cross-attention is assembled from the action-grounded annotation fields according to the template in Figure~\ref{fig:dit_prompt}.
The first segment uses an absolute environment description (\texttt{caption\_abs}) to anchor the scene, while subsequent segments switch to a relative environmental change (\texttt{caption\_delta}) so that the generator models state transitions rather than re-describing the full scene.
The same template is reused at inference for both the offline (scripted) and closed-loop (VLM-driven) variants of \name{}, with each field provided either by the dataset annotation (offline) or the planner output (closed-loop).

\begin{figure}[t]
    \begin{center}
    \includegraphics[width=\textwidth]{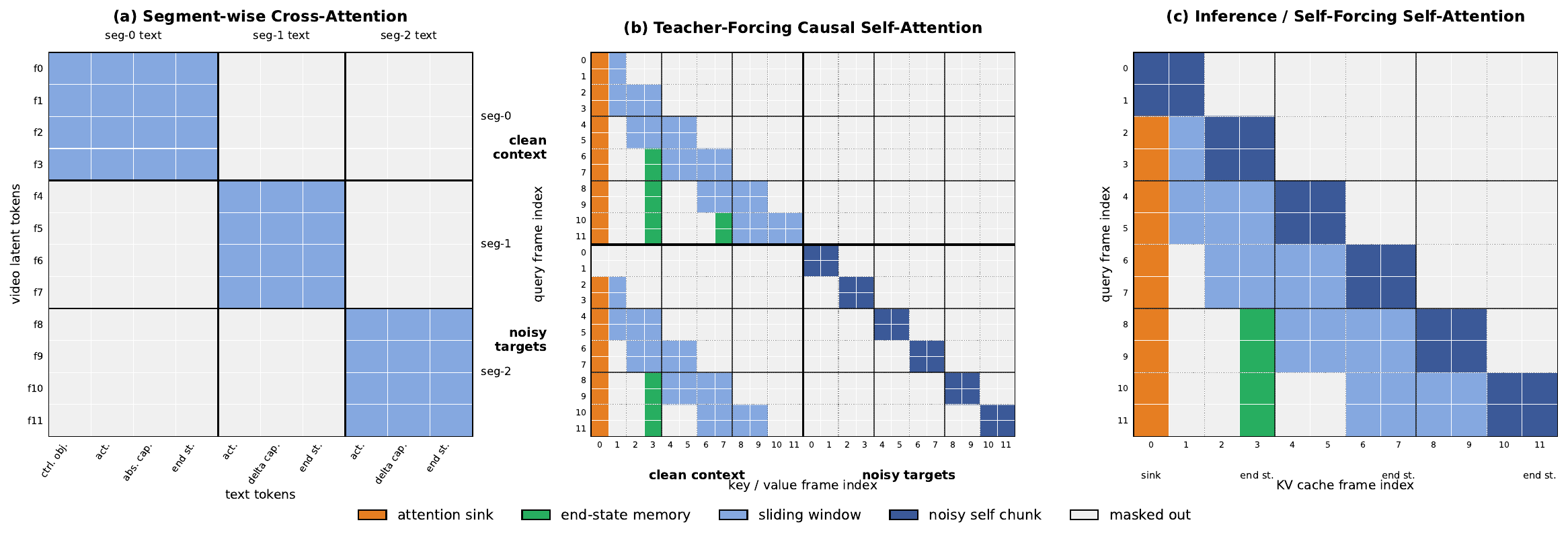}
    \end{center}
    \vspace{-0.3cm}
    \caption{\textbf{Attention masks of the DiT generator across training stages.}
    (a) Stage~I: segment-wise cross-attention, (b) Stage~II: teacher-forcing causal self-attention on the concatenated [clean $|$ noisy] sequence, and (c) Stage~III: inference self-attention, where the clean half collapses into the KV cache with sink and end-state memory pinned.}
    \label{fig:attn_mask}
\end{figure}

\subsubsection{Stage I: Bidirectional SFT}

Starting from Wan2.1-T2V-14B~\citep{wan2025wan}, we incorporate the action-grounded conditioning of Section~\ref{subsec:dit} under the original bidirectional self-attention.
With the action-FiLM projection zero-initialized, the new conditioning channel begins as identity.
Given a clip with $J$ segments, the cross-attention mask is block-diagonal:
\begin{equation}
    \mathbf{M}^{\text{xattn}}_{p,q} = \mathbf{1}[\mathrm{seg}(p) = \mathrm{seg}(q)],
\end{equation}
where $p$ indexes a video latent token, $q$ indexes a text token, and $\mathrm{seg}(\cdot)$ returns the owning segment (Figure~\ref{fig:attn_mask}(a)).
For video latents $\mathbf{X}_\sigma\coloneqq(1-\sigma)\,\mathbf{X}_0+\sigma\,\boldsymbol{\epsilon}$ with $\boldsymbol{\epsilon}\sim\mathcal{N}(\mathbf{0},\mathbf{I})$ and diffusion time $\sigma\in[0,1]$, we minimize the flow-matching loss~\citep{liu2023flow,lipman2023flow}:
\begin{equation}
    \mathcal{L}_{\text{SFT}}(\psi)\coloneqq\omega(\sigma)\cdot\big\| v_\psi(\mathbf{X}_\sigma,\,\sigma,\,\mathbf{T},\,\mathbf{a},\,\mathbf{M}^{\text{xattn}})-(\boldsymbol{\epsilon}-\mathbf{X}_0)\big\|_2^2,
\end{equation}
where $\mathbf{T}$ stacks the per-segment T5 embeddings~\citep{raffel2020exploring} of the structured captions, and $\mathbf{a}$ is the per-segment SigLIP action label embeddings~\citep{tschannen2025siglip}.

\subsubsection{Stage II: Teacher-Forcing Causal SFT}

Stage~II converts the bidirectional backbone into a chunk-wise causal generator while inheriting all Stage~I conditioning interfaces.
Each training clip is duplicated into a clean half $\mathbf{X}_0$ and a noisy half $\mathbf{X}_\sigma$, concatenated into a single sequence of length $2N$, and processed under the mask $\mathbf{M}^{\text{causal}}$ in Figure~\ref{fig:attn_mask}(b).
This separates noise from clean context within one forward pass and matches the Stage~III KV-cache layout exactly.
Let $B$ be the chunk size, $R$ the sink size, $W$ the sliding-window length, and $\mathcal{E}\subset[0,N)$ the latent indices of the end-state frame of every completed segment.
With $\bar{x}\coloneqq x\bmod N$, $c(x)\coloneqq\lfloor\bar{x}/B\rfloor$, and chunk-end upper bound $u_i\coloneqq(c(i)+\mathbf{1}[i<N])\,B$,
\begin{equation}
\begin{aligned}
    \mathbf{M}^{\text{causal}}_{ij}
    &=
    \begin{cases}
        \mathrm{Vis}(i,j),     & j\in[0,N),\\
        \mathbf{1}[c(i)=c(j)], & i,j\in[N,2N),\\
        0,                     & \text{otherwise},
    \end{cases} \\
    \mathrm{Vis}(i,j)
    &\coloneqq
    \mathbf{1}[\bar{j}<u_i]\cdot
    \big(\mathbf{1}[\bar{j}\ge u_i-W]\,\vee\,\mathbf{1}[\bar{j}<R]\,\vee\,\mathbf{1}[\bar{j}\in\mathcal{E}]\big),
\end{aligned}
\end{equation}
unifying chunked causality with the union of sliding window, attention sink~\citep{xiao2024efficient}, and end-state memory $\mathcal{E}$.
The end-state memory pins the last latent frame of each completed segment, yielding an action-grounded summary of the realized post-action world state without any retrieval module.
The flow-matching residual is restricted to the noisy half:
\begin{equation}
    \mathcal{L}_{\text{TF}}(\psi)\coloneqq\omega(\sigma)\cdot\big\| v_\psi^{\text{noisy}}([\mathbf{X}_0,\,\mathbf{X}_\sigma],\,\sigma,\,\mathbf{T},\,\mathbf{a},\,\mathbf{M}^{\text{causal}})-(\boldsymbol{\epsilon}-\mathbf{X}_0)\big\|_2^2.
\end{equation}
Rotary embeddings~\citep{su2024roformer} are re-assigned dynamically within the active window so that training and inference share a fixed positional range.

\subsubsection{Stage III: Self-Forcing Distillation}

The few-step student $p_\psi$ is initialized from Stage~II, while the Stage~I bidirectional checkpoint provides both the frozen teacher $S_\text{real}$ and the initialization of the online fake-score model $S_\text{fake}$~\citep{DMD}.
At rollout, the clean half of the Stage~II sequence collapses into the KV cache and only the current denoising chunk remains as a noisy query, yielding the inference mask in Figure~\ref{fig:attn_mask}(c).
Sink and end-state memory $\mathcal{E}$ are pinned across all sliding-window evictions, so each segment's post-action world state remains accessible for the rest of the rollout.
At each iteration, the student draws a multi-segment trajectory $\hat{\mathbf{X}}_0^{1:S}$ in $4$ denoising steps and updates via Distribution Matching Distillation (DMD)~\citep{yin2024improved,yin2025causvid}:
\begin{equation}
    \nabla_\psi\mathcal{L}_{\text{DMD}}\coloneqq-\mathbb{E}_{\hat{\mathbf{X}}_0^{1:S}\sim p_\psi,\,\sigma}\!\left[\big(S_\text{real}(\hat{\mathbf{X}}_0^{1:S},\sigma)-S_\text{fake}(\hat{\mathbf{X}}_0^{1:S},\sigma)\big)\frac{\partial\hat{\mathbf{X}}_0^{1:S}}{\partial\psi}\right].
    \label{equ:dmd}
\end{equation}
Both scores condition on the same per-segment captions and action-injected FiLM as the student, so the teacher steers the student towards $p_\sigma^{\text{teacher}}$ conditioned on each action rather than an unconditional video prior.
Together with $\mathcal{E}$, this enables prompt-to-prompt switching across segments without KV-cache refreshing or boundary blending~\citep{yang2025longlive,yesiltepe2025infinity,krea_realtime_14b,yuan2026helios}.

\paragraph{Partial Freezing for 14B DMD}
DMD at the 14B scale is very expensive, as training requires simultaneously hosting a trainable student, a trainable fake-score model, a frozen teacher score model, and a frozen EMA.
Even with FSDP and SP, updating both models end-to-end exceeds the compute budget.
We therefore adopt a partial-freezing strategy.
For the student, we freeze the first $25\%$ of DiT layers inherited from Stage~II to preserve stable low-level spatio-temporal representations while adapting the remaining layers to the few-step regime.
For the fake-score model, we freeze the first $75\%$ of DiT layers from Stage~I and update only the later layers, which are more directly responsible for estimating the online distributional gap.
This reduces optimizer state and activation memory while preserving distillation quality in our internal validation.

\subsection{Details of VLM Planner and Verifier}\label{apx:vlm}

The VLM planner and verifier share a single Qwen3-VL-2B~\citep{bai2025qwen3} backbone with LoRA fine-tuning, and operate in \textbf{four} prompting modes for different tasks:
(1) The \textbf{\textsc{initial}} mode takes the global instruction and the first frame, and outputs a full seg-0 specification (control object, action label, absolute caption, end state, duration).
(2) The \textbf{\textsc{pred}} mode takes the history context and predicts the next segment (action label, caption delta, end state, duration).
(3) The \textbf{\textsc{judge}} mode takes generated frames plus the intended specification, and returns per-field agreement flags and a verdict $\in\{\textsc{end}, \textsc{continue}, \textsc{re-generate}\}$.
(4) The \textbf{\textsc{refine}} mode revises a failed specification based on the verifier feedback.
The first three modes are trained via SFT followed by GRPO as described in Section~\ref{subsec:vlm}, while \textsc{refine} leverages the schema knowledge already acquired after the training.

\subsubsection{History Summary and Specification Refinement}\label{apx:history_and_refine}

\vspace{-0.1cm}
\paragraph{History Summary}
To keep the VLM context bounded, similar to the memory mechanism in DiT (Section~\ref{subsec:dit}), the VLM planner organizes its history $\mathcal{H}_{t-1}$ into three zones: (1) a \textbf{sink} that always retains seg-0 in full (text + key frames) as a global anchor, (2) a \textbf{context summary} that compresses skipped intermediate segments into a deterministic text block (under 100 tokens), and (3) a \textbf{window} of the most recent $N{=}2$ segments with full text and key frames.
The context summary preserves the action chain (\texttt{Story so far}), the last skipped segment's scene description (\texttt{Current scene} from \texttt{caption\_delta}), and its end state (\texttt{Last end state}).

\vspace{-0.3cm}
\paragraph{Specification Refinement}\label{apx:spec_refine}
In a few-step distilled generator, noise re-sampling yields limited diversity, so naive re-generation brings only marginal gains (Table~\ref{tab:ablation}(d1) and (d2)).
We instead achieve diversity through \emph{conditioning change}: when the verifier returns $d_t = \textsc{re-generate}$ with per-field flags $(m^a, m^c, m^e)$, the failing fields are annotated with \texttt{(NEEDS FIX)} and passed to the \textsc{refine} prompt.
The planner modifies only those fields, providing the generator with a different text conditioning signal.
This loop runs up to $K{=}2$ times without any additional training.

\subsubsection{System and User Prompts}

Figure~\ref{fig:system_prompt} presents the complete system prompts for all four modes, and Figure~\ref{fig:prompt_examples} shows a complete predict prompt with the history structure, and a specification refinement input.

\begin{figure}[t]
    \centering
    \fcolorbox{blue!50}{blue!5}{\begin{minipage}{0.96\textwidth}
        \small\textbf{System Prompt: Initial Prediction (\textsc{initial})}\\[3pt]
        \ttfamily\scriptsize\raggedright
        You are a video understanding assistant. Given the first frame of a video or a global caption of a video, produce a structured caption in JSON format.\par\vspace{3pt}
        You must output a JSON object with these fields:\par
        - "control\_object": A detailed physical description of the main character or agent (appearance, clothing, distinguishing features). If no clear agent, describe the main subject.\par
        - "action\_label": A short imperative phrase (5-10 words) describing the main action in this segment.\par
        - "caption\_abs": A 2-4 sentence description of the scene, environment, and what happens in this segment.\par
        - "end\_state": One sentence describing the visual state at the end of this segment.\par
        - "duration": A float estimating the segment duration in seconds.\par\vspace{3pt}
        Output ONLY valid JSON. No markdown fences, no extra text.
    \end{minipage}}
    \fcolorbox{teal!50}{teal!5}{\begin{minipage}{0.96\textwidth}
        \small\textbf{System Prompt: Next-Segment Prediction (\textsc{pred})}\\[3pt]
        \ttfamily\scriptsize\raggedright
        You are a video prediction assistant. Given what happened in previous segments (text + key frames), predict what will happen in the NEXT segment.\par\vspace{3pt}
        You must output a JSON object with these fields:\par
        - "action\_label": A short imperative phrase (5-10 words) predicting the main action in the next segment.\par
        - "caption\_delta": 1-2 sentences predicting what will CHANGE compared to the previous segment (new actions, scene changes, camera movement, etc.).\par
        - "end\_state": One sentence predicting the visual state at the end of the next segment.\par
        - "duration": A float estimating the segment duration in seconds.\par\vspace{3pt}
        Output ONLY valid JSON. No markdown fences, no extra text.
    \end{minipage}}
    \fcolorbox{purple!50}{purple!5}{\begin{minipage}{0.96\textwidth}
        \small\textbf{System Prompt: Verification (\textsc{judge})}\\[3pt]
        \ttfamily\scriptsize\raggedright
        You are a video generation quality judge. Given frames from a video segment and the intended caption describing what SHOULD happen, evaluate whether the segment matches the intended caption.\par\vspace{3pt}
        You must output a JSON object with exactly these fields, in this order:\par
        - "action\_match": true if the frames show the described action, false otherwise.\par
        - "caption\_match": true if the scene matches the caption description, false otherwise.\par
        - "end\_state\_match": true if the intended end state has been reached, false otherwise.\par
        - "reason": One sentence explaining your overall assessment.\par
        - "verdict": "end" if all fields match and visual quality is acceptable, "continue" if the action is still in progress but on track, "regenerate" if the content is wrong or quality is poor.\par\vspace{3pt}
        Output ONLY valid JSON. No markdown fences, no extra text.
    \end{minipage}}
    \fcolorbox{orange!60}{orange!5}{\begin{minipage}{0.96\textwidth}
        \small\textbf{System Prompt: Specification Refinement (\textsc{refine})}\\[3pt]
        \ttfamily\scriptsize\raggedright
        You are a video generation planner revising a failed specification. You will receive the original spec, the judge's per-field assessment, and frames from the failed generation.\par\vspace{3pt}
        Rules:\par
        1. ONLY revise fields marked NEEDS FIX. Copy passing fields verbatim.\par
        2. Stay close to the original intent. Make minimal, targeted changes.\par
        3. If the action was cut short, increase the duration.\par
        4. If the end state was not reached, make it more specific or achievable.\par\vspace{3pt}
        You must output a JSON object with these fields:\par
        - "action\_label": A short imperative phrase (5-10 words).\par
        - "caption\_delta": 1-2 sentences describing the intended scene change.\par
        - "end\_state": One sentence describing the intended end state.\par
        - "duration": A float estimating the duration in seconds.\par\vspace{3pt}
        Output ONLY valid JSON. No markdown fences, no extra text.
    \end{minipage}}
    \caption{\textbf{System Prompts.} The four prompting modes cover initial specification from a frame or global caption, next-segment prediction from history context, verification of generated frames against the intended specification, and refinement of failing fields.}
    \label{fig:system_prompt}
\end{figure}

\begin{figure}[t]
    \centering
    \fcolorbox{cyan!50}{cyan!5}{\begin{minipage}{0.96\textwidth}
    \small\textbf{(a) Predict User Prompt (Segment $t{=}5$)}\\[3pt]
    \ttfamily\scriptsize\raggedright
    \textbf{[System]} You are a video prediction assistant. ...\par\vspace{3pt}
    \textbf{[User]}\par
    Main character: A muscular warrior wearing iron plate armor with a fur-lined cloak, carrying a large battleaxe.\par\vspace{2pt}
    \textrm{\rule{0.95\textwidth}{0.3pt}}\par
    \textbf{Segment 0 (3.5s) [Sink]} ~~<image> <image>\par
    Action: Approach the frost giant\par
    Caption: The warrior walks steadily across a snowy mountain pass toward a towering frost giant.\par
    End state: The warrior stands 10 meters from the giant, weapon raised.\par\vspace{2pt}
    \textrm{\rule{0.95\textwidth}{0.3pt}}\par
    \textbf{Context summary (segments 1 to 2)}\par
    - Completed: 3 segments\par
    - Story so far: Approach the frost giant $\to$ Strike with axe $\to$ Dodge counterattack\par
    - Current scene: The warrior leaps sideways as the giant's fist slams into the snow\par
    - Last end state: The warrior lands in a crouch beside the giant, unharmed\par\vspace{2pt}
    \textrm{\rule{0.95\textwidth}{0.3pt}}\par
    \textbf{Segment 3 (3.1s) [Window]} ~~<image> <image>\par
    Action: Reposition behind rocks\par
    Delta: The warrior rolls behind a cluster of snow-covered boulders.\par
    End state: The warrior is crouching behind rocks, catching breath.\par\vspace{2pt}
    \textrm{\rule{0.95\textwidth}{0.3pt}}\par
    \textbf{Segment 4 (2.8s) [Window]} ~~<image> <image>\par
    Action: Charge forward from cover\par
    Delta: The warrior bursts out from behind the rocks and sprints toward the staggering giant.\par
    End state: The warrior is running at full speed with weapon raised.\par\vspace{2pt}
    \textrm{\rule{0.95\textwidth}{0.3pt}}\par
    Based on the history above, predict what happens in the NEXT segment (segment 5). Output ONLY valid JSON.
    \end{minipage}}
    \fcolorbox{yellow!60}{yellow!5}{\begin{minipage}{0.96\textwidth}
    \small\textbf{(b) Spec Refinement User Prompt}\\[3pt]
    \ttfamily\scriptsize\raggedright
    \textbf{[System]} You are a video generation planner revising a failed specification. ...\par\vspace{3pt}
    \textbf{[User]} ~~<image> <image> \textrm{\scriptsize(frames from the failed generation)}\par\vspace{2pt}
    Original spec: \{"action\_label": "Strike the giant with a sweeping blow", "caption\_delta": "The warrior swings the axe in a wide arc toward the giant's torso", "end\_state": "The giant staggers backward", "duration": 3.0\}\par\vspace{2pt}
    Judge assessment:\par
    - action\_match: true\par
    - caption\_match: false \textbf{(NEEDS FIX)}\par
    - end\_state\_match: false \textbf{(NEEDS FIX)}\par
    - reason: The frames show a swing motion but it misses the target entirely.\par\vspace{2pt}
    Revise the spec to address the NEEDS FIX fields. Output ONLY valid JSON.
    \end{minipage}}
    \caption{\textbf{Prompt Examples.} (a) The predict prompt with three-zone history: sink (seg-0), context summary (compressed), and window (two most recent segments). (b) A spec refinement input showing per-field pass/fail annotations from the verifier.}
    \label{fig:prompt_examples}
\end{figure}

\subsubsection{Reward and Training}\label{apx:reward}

\paragraph{GRPO Reward Panel}
The VLM is trained with GRPO under task-specific outcome reward models, which are listed in Table~\ref{tab:reward_panel} and instantiate Equation~\ref{eq:vlm_reward}.

The format reward is a binary indicator $R_\mathrm{fmt}(Y) = 0.2 \cdot \mathbf{1}[\text{valid}(Y)]$.
The field-match reward for \textsc{initial} is a weighted BLEU-1:
\begin{equation}
    R_\mathrm{match}^{\textsc{initial}} = 0.3\,B_1(a, a^\star) + 0.3\,B_1(c^{\text{abs}}, c^{\text{abs}\star}) + 0.2\,B_1(e, e^\star) + 0.2\,B_1(g, g^\star),
\end{equation}
where $a$, $c^{\text{abs}}$, $e$, $g$ denote action label, absolute caption, end state, and control object.
For \textsc{pred}, the primary signal is $R_\mathrm{match}^{\textsc{pred}} = B_1(a, a^\star)$.
Duration is rewarded via bounded relative MAE: $R_\mathrm{dur} = \max(0,\; 0.3(1 - |T - T^\star|/(T^\star + 0.5)))$.
The judge-as-reward uses a frozen verifier $p_{\bar\theta}$:
\begin{equation}
    R_\mathrm{judge\text{-}as\text{-}reward}(Y, V_t^\star) =
    \begin{cases}
        +1.0 & \text{if } p_{\bar\theta}(\textsc{judge} \mid Y, V_t^\star) = \textsc{end}, \\
        -0.5 & \text{if } p_{\bar\theta}(\textsc{judge} \mid Y, V_t^\star) = \textsc{re-generate}, \\
        \phantom{+}0.0 & \text{otherwise}.
    \end{cases}
\end{equation}

\paragraph{Training Configuration}
Table~\ref{tab:vlm_training} summarizes both training stages.
SFT serves as a format prior (loss saturates within a few hundred steps).
GRPO converges within 400 to 600 steps, with early stopping to prevent verdict collapse.

\begin{table}[t]
    \centering
    \caption{\textbf{GRPO Reward Panel.} Each reward term activates only for its task and returns 0 otherwise.}
    \label{tab:reward_panel}
    \small
    \begin{tabular}{@{}llcl@{}}
        \toprule

        \textbf{Reward} & \textbf{Task} & \textbf{Scale} & \textbf{Description} \\

        \midrule

        \texttt{format} & all & $[0, 0.2]$ & JSON schema validity \\
        \texttt{caption\_match} & \textsc{initial} & $[0, 1.0]$ & Weighted BLEU-1 across 4 fields \\
        \texttt{duration\_mae} & \textsc{initial}/\textsc{pred} & $[0, 0.3]$ & Duration prediction accuracy \\
        \texttt{action\_match} & \textsc{pred} & $[0, 1.0]$ & Action label BLEU-1 \\
        \texttt{judge\_as\_reward} & \textsc{pred} & $[-0.5, 1.0]$ & Frozen verifier verdict on predicted spec \\
        \texttt{verdict} & \textsc{judge} & $[0, 1.0]$ & Verdict correctness \\
        \texttt{field\_match} & \textsc{judge} & $[0, 0.3]$ & Per-field bool accuracy \\
        \texttt{regen\_penalty} & \textsc{judge} & $[-0.2, 0]$ & False-positive re-generate penalty \\

        \bottomrule
    \end{tabular}
\end{table}

\begin{table}[t]
    \centering
    \caption{\textbf{VLM Training Configuration.}}
    \label{tab:vlm_training}
    \small
    \begin{tabular}{@{}lll@{}}
    \toprule
    & \textbf{SFT (Format Prior)} & \textbf{GRPO (RL Post-Training)} \\
    \midrule
    Base & Qwen3-VL-2B-Instruct & SFT checkpoint \\
    Adapter & LoRA rank 16, $\alpha{=}32$ & LoRA rank 16, $\alpha{=}32$ \\
    Data & 273K (init 11\% / pred 28\% / judge 61\%) & 60K prompts (init 20\% / pred 32\% / judge 48\%) \\
    Epochs / Steps & 1 epoch & 600 steps (early stop at 400 to 600) \\
    LR & 1e-4 (cosine) & 5e-6 (constant) \\
    Group size & $-$ & 8 \\
    KL coeff. & $-$ & 0.01 \\
    \bottomrule
    \end{tabular}
\end{table}

\section{Additional Results}\label{apx:results}
\begin{figure}[p]
    \begin{center}
    \includegraphics[width=0.94\textwidth]{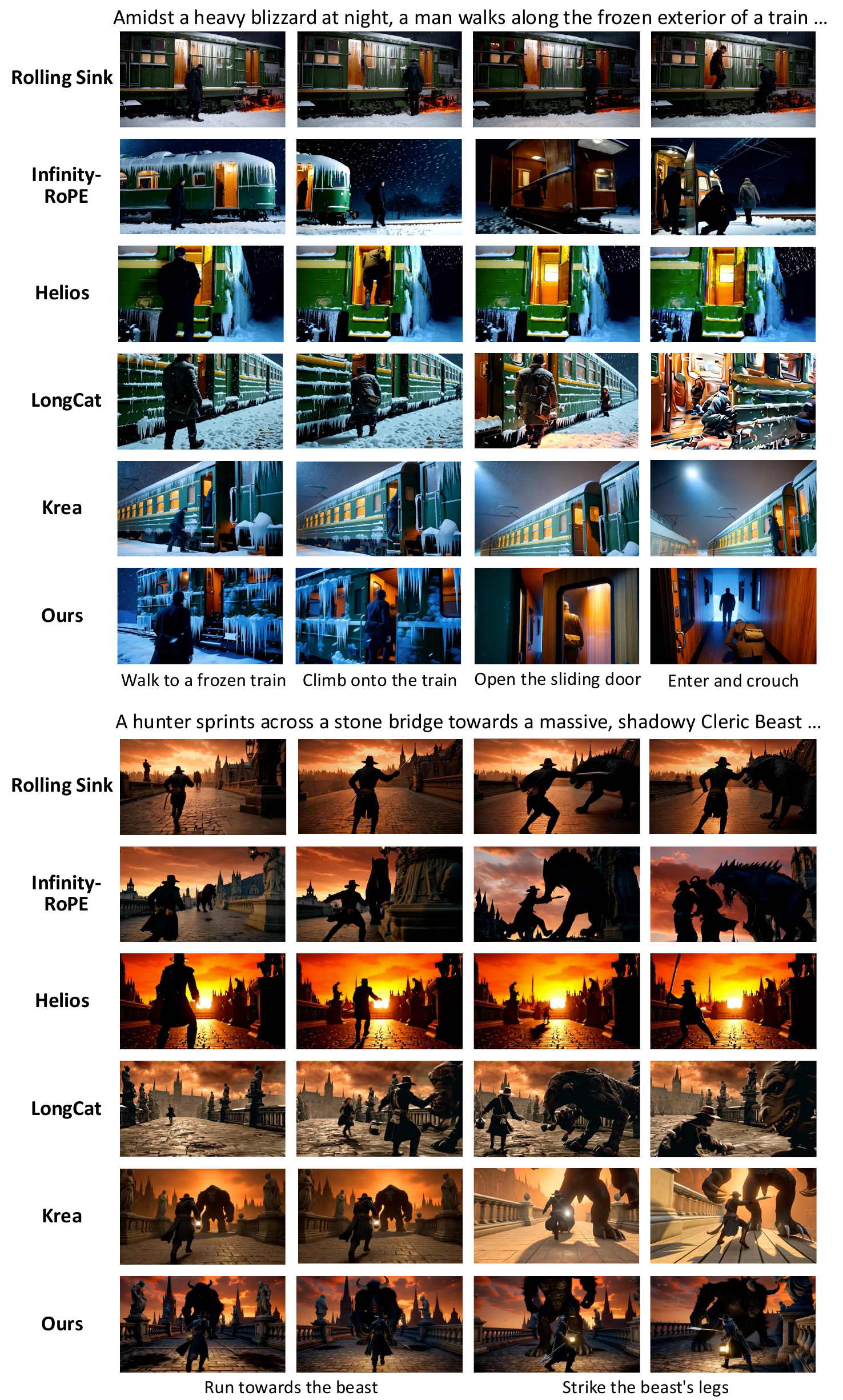}
    \end{center}
    \vspace{-0.3cm}
    \caption{\textbf{Visualization results} for baselines and \name{} under the same global caption (top) and per-segment action labels (bottom).}
    \label{fig:results-apx0}
\end{figure}

\begin{figure}[p]
    \begin{center}
    \includegraphics[width=0.94\textwidth]{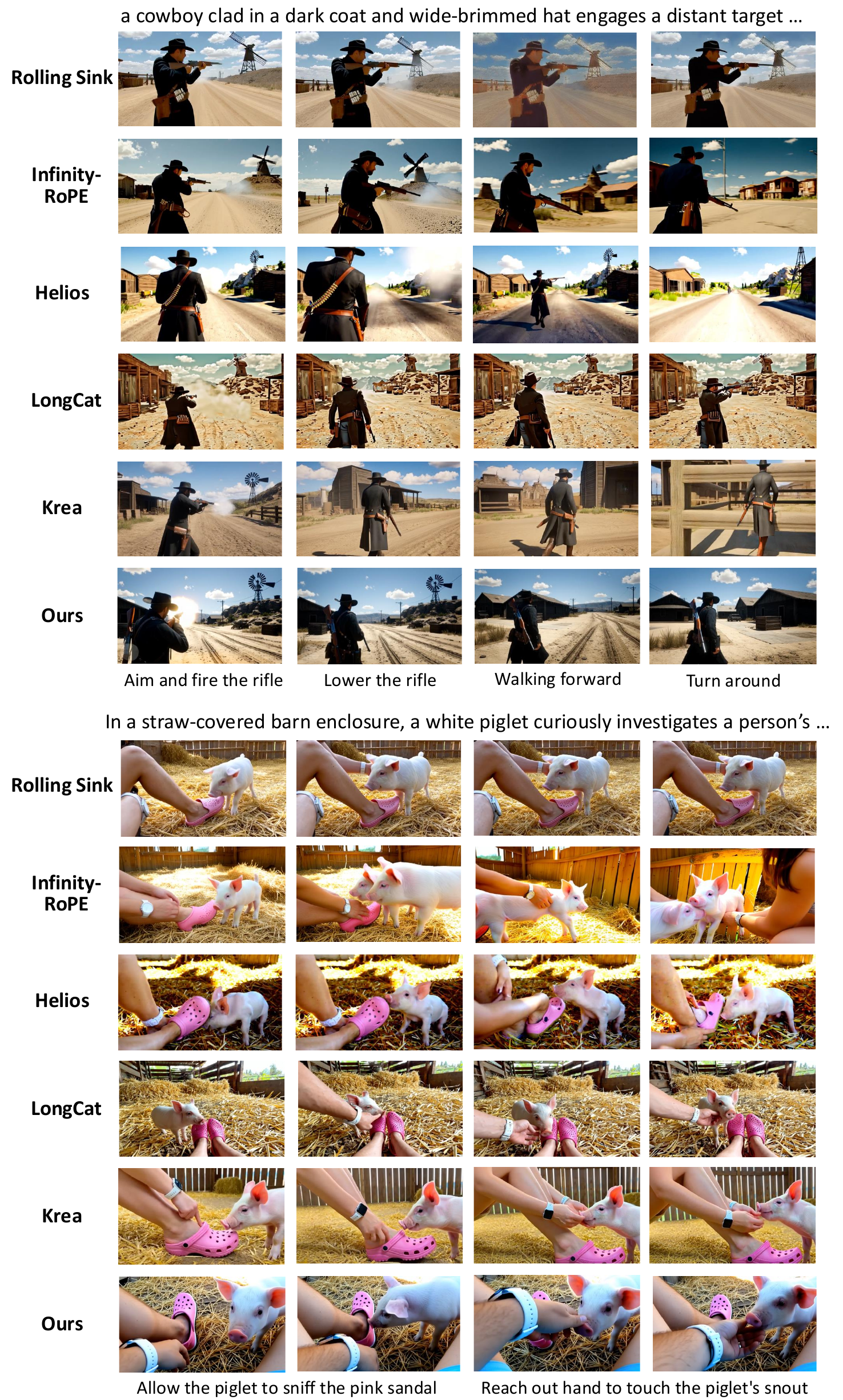}
    \end{center}
    \vspace{-0.3cm}
    \caption{\textbf{Visualization results} for baselines and \name{} under the same global caption (top) and per-segment action labels (bottom).}
    \label{fig:results-apx1}
\end{figure}

We provide more visualization results for comparison and evaluation in Figures~\ref{fig:results-apx0} and~\ref{fig:results-apx1}.

\section{Limitations and Future Work}\label{apx:limit}

\name{} decouples reasoning from generation in video world modeling through an agentic framework, enabling autonomous long-horizon simulation that open-loop systems struggle to sustain.
However, several limitations remain.
Firstly, planning quality is bounded by the capability of the underlying VLM: complex multi-step causal chains with subtle preconditions can produce specifications that are schema-valid but physically implausible, which exhausts the retry budget or, once accepted, propagates into long-horizon drift.
Out-of-distribution action chains beyond our annotation coverage can amplify this effect.
A systematic OOD evaluation across action vocabularies, viewpoints, and physical regimes, as well as physics-level evaluation in simulators with ground-truth states, is left to future work.
Beyond planning fidelity, the closed-loop verification and re-generation mechanism adds inference overhead proportional to the retry budget $K$, limiting throughput in latency-sensitive settings.
More broadly, the agentic framework introduces a structural barrier to real-time generation, breaking the continuous pipeline that streaming causal DiTs otherwise enable.
Achieving real-time rollout will require non-trivial asynchronous engineering, such as overlapping VLM planning with DiT generation, speculative execution of the next segment before the current one is verified, or distilling verification into a lightweight head running alongside the generator.

\paragraph{Failure Attribution}\label{apx:failure}
We attribute each failure to the earliest module at which the error becomes observable, and to the intervention that recovers it.
\begin{itemize}[leftmargin=12pt, topsep=0pt]
    \item \textbf{Planner failures.} The specification is schema-valid but omits a necessary precondition or conflicts with the accepted world state, so it is infeasible before generation starts.
    Resampling under the same specification cannot resolve such inconsistencies, while editing the action or end state can.
    \item \textbf{Generator failures.} The specification is feasible, but the segment does not complete the requested action, contact, or state transition.
    A fresh sample under the same specification can succeed, indicating stochastic execution errors rather than planning errors.
    \item \textbf{Verifier failures.} The verdict disagrees with the visible match between segment and specification.
    False acceptance is the most harmful case, since an incorrect end state enters the accepted history and propagates, whereas false rejection only costs computation.
\end{itemize}
Table~\ref{tab:ablation}(d1) separates the first two cases: resampling under a fixed specification recovers part of the generator failures, while field-level refinement further improves caption alignment and semantic drift.
Figure~\ref{fig:verify}(c) shows that planning failures concentrate on the end state, followed by caption delta and action label, while duration rarely fails, so the resulting world state is the hardest field to predict.

Several directions are worth pursuing.
The plug-and-play schema design means a stronger VLM backbone directly improves both planning and verification quality without retraining the DiT, so future VLM advances translate naturally to better rollout.
A more principled fix would be to apply GRPO jointly to the VLM planner and the DiT generator under the shared contract reward, enabling fully cooperative optimization rather than sequentially trained components.
Beyond these improvements, extending the framework to embodied and robotic settings is a natural next step: in those domains, ground-truth physical state observations can replace VLM-based verification, providing stronger and more reliable supervision for both planning and generation.

\section{Broader Impacts}\label{apx:broader}

\name{} enables long-horizon, action-grounded video simulation, with direct benefits for embodied AI research, interactive world modeling, and video content creation.
The primary risk is that improved generative fidelity lowers the barrier to creating deceptive synthetic videos.
We mitigate this by applying safety filtering throughout dataset curation.
The action-state contract structure also makes generated content more auditable than end-to-end black-box synthesis, which may assist forensic detection.
The dataset is built from license-screened public and internal sources.

\end{document}